\documentclass[10pt,twocolumn,letterpaper]{article}
\usepackage[final]{iccv}
\usepackage{array}

\ifdefined\XeTeXversion
  \usepackage[no-math]{fontspec}
  ="[texgyretermes-bold.otf]/OT:script=latn;language=dflt;mapping=tex-text;" at 11pt
  ="[texgyretermes-bold.otf]/OT:script=latn;language=dflt;mapping=tex-text;" at 10pt
\fi
\newcommand{\gpurender}{%
ResNet-50 & 23.91 & 22.93 & 46.37 & 59.33\\
ResNet-101 & 42.90 & 22.82 & 46.30 & 59.11\\
ViT-S/4 & 21.52 & 22.39 & 45.11 & 57.57\\
ViT-B/4 & 85.37 & 22.27 & 44.85 & 57.07\\
}

\definecolor{iccvblue}{rgb}{0.21,0.49,0.74}
\usepackage[pagebackref,breaklinks,colorlinks,allcolors=iccvblue]{hyperref}
\def\paperID{*****}
\def\confName{ICCV}
\def\confYear{2027}
\newcommand{\family}{\mathcal F_D}
\newcommand{\W}{W_D}
\newcommand{\pix}{\mathcal P}
\newcommand{\reads}{\mathcal T}
\newcommand{\cand}{\mathcal C}
\newcommand{\archtitle}{What Must Survive Compression? Observable Equivalence and Raster Repair for Exact Local Feature Replay}
\title{\archtitle}
\author{Xingchen Liu\\Sichuan University\\\texttt{lxc-em5158@outlook.com}\\\url{https://lstar404.github.io}}
\hypersetup{pdftitle={What Must Survive Compression? Observable Equivalence and Raster Repair for Exact Local Feature Replay},pdfauthor={Xingchen Liu},pdfsubject={Local feature archives, exact replay, image coding}}
\begin{document}
\maketitle
\begin{abstract}
Can a lossy image archive retain enough evidence to rerun a feature extractor whose scoring rule is chosen after encoding? For a declared family of scorers over fixed coarse proposals with bounded local rescoring, the central object is the set of sites that could ever be selected. We prove that two images are indistinguishable for the entire family if and only if they share this possible-winner set and identical raw patches there. This observable-equivalence theorem turns a possible-optimality test into a precise archival target and a conditional counting bound. We also give a finite raster repair that writes the required observations into an ordinary image. Since quantization can promote new competitors even when original candidate patches are intact, encoder and decoder alternate between rerunning the detector and restoring the source reads of newly competitive sites; termination does not require the spurious set to shrink monotonically. On 950 held views exact replay is achieved below lossless JPEG XL at the primary operating point; coding efficiency is a separate profile-dependent question, with a sparse-residual baseline beating that primary stream while the separate PYR1 profile retains an 8.80\% advantage. Downstream experiments establish repeatability of decisions and match sets, not a general accuracy or localization gain. Unrestricted future detectors can require almost every source pixel.
\end{abstract}
\section{Introduction}
A stereo survey may outlive the feature extractor that built its first map.
Storing a list of points fixes their locations. Storing their patches permits a new descriptor, but excludes other points that a new scorer might promote.
Can we retain the freedom to change the extractor without storing every image losslessly?

We specify the program's access to the image before its weights are known.
In the basic setting, a program sees a coarse frame, inspects raw patches at corner proposals, adds bounded scores and keeps a spatially distributed list.
Descriptors can process all selected patches jointly.
We ask whether each new program gives the same result on the original and the reconstruction, including any errors it makes.

\begin{figure*}[t]
\centering
\includegraphics[width=.98\textwidth]{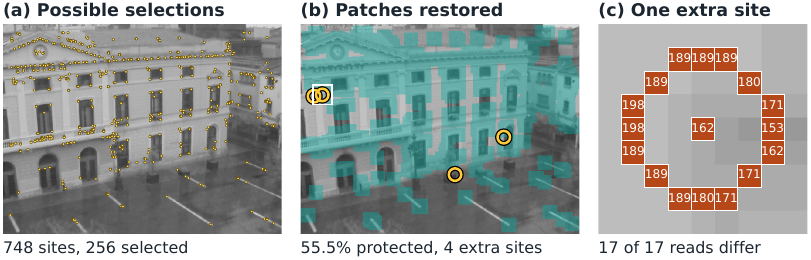}
\caption{\textbf{Why local pixel fidelity is insufficient.}
HPatches \texttt{i\_ajuntament}, image 1~\cite{hp}.
(a) Yellow points can enter some admissible selection.
(b) Restoring their patches (teal) creates four additional possible selections (rings).
(c) At one such center, $(49,161)$, all 17 detector reads differ from the source.
The displayed values give a FAST score of 26. Restoring 61 distinct reads across the four sites costs 28 bytes and recovers the original set.}
\label{fig:example}
\end{figure*}

Restoring the selected patches alone can change the list.
In Fig.~\ref{fig:example}, quantization raises a corner response from 19 to 26.
That location passes the detection threshold and can now displace an original keypoint, even though every patch the original program could have selected is intact.

Our starting point is a classical possible-optimality test for uncertain weights~\cite{kasperski,fortin}.
From this test we obtain the set of locations that any admissible future model can select.
Our first result identifies exactly when two images are interchangeable for the entire family.
The resulting criterion gives both an encoding target and a conditional lower bound on the number of distinguishable archives.
Our second result is a construction.
It restores the required observations in a conventional raster, so a downstream program can run the detector again without access to an auxiliary list.
A converse explains why a small receptive field alone buys little freedom to discard pixels.
The equivalence is exact for the full declared family, whose bonuses can single out one site and whose descriptors reveal individual pixels; for narrower shared scorers it remains sufficient but need not be minimal. These two objects—the observable-information equivalence and its finite raster realization—are our main contributions; bitstream design is a separate systems question that we evaluate afterward.
The guarantee concerns deterministic integer reconstruction and selection, not bit-identical floating-point training or neural inference across hardware, precision or batch layout (supplement).

We test new networks and query-dependent ranking on one frozen archive.
We then consider a harder case: a learned detector scanning every valid center at several scales.
Bounding changes to its output layer gives a finite set of sites to protect before the new weights are known.
This requires a different encoding profile. A separate joint profile supports both front ends in one image.

The supplement also preserves earlier interface studies under separate protocols: verification of two frozen classifiers, replay of a first pooling layer, and a descriptor-replacement test in which a repaired FAST archive is queried first by upright ORB and then by HardNet.
Their rates are kept separate from the primary and PYR1 profiles.

\section{Related work}
\paragraph{Images for future tasks.}
Dubois et al.~\cite{dubois} study rate and predictive performance for tasks that respect prescribed invariances.
Guo et al.~\cite{guo} evaluate a shared image representation on multiple tasks, including unseen ones.
We require equality on each input under a declared observation rule.
This criterion covers low-accuracy models as well as accurate ones and makes changes in point order observable.
Task-aware rate--distortion optimization~\cite{fer}, weighted task distortion~\cite{unitac}, compact descriptor learning~\cite{dong} and compressed-map localization~\cite{maploc} optimize a representation or task objective largely known at encoding, not per-input replay for a later scorer.

\paragraph{Local features and compressed images.}
Handcrafted features~\cite{sift,fast}, learned patch descriptors~\cite{hardnet}, and joint or decoupled systems~\cite{xfeat,dedode} make different choices about detection and description.
R2D2~\cite{r2d2} and Key.Net~\cite{keynet} learn reliable or multiscale keypoint responses and suppression, while Hadsell et al.~\cite{hadsell} learn descriptors through invariant correspondence training.
Our guarantee is complementary: it fixes a detector architecture and only requires that the later scorer's changes remain in a bounded family, so learned reliability or supervision cannot be substituted for the protection of all sites that such a scorer may select.
Chao and Steinbach~\cite{chao11} study SIFT preservation in JPEG, and Chao et al.~\cite{chao15} transmit keypoint information to improve feature extraction.
Storing keypoint metadata is effective when the scoring function is known.
Here a future scorer may replace a stored winner with a previously unselected site.
The same archive must work for every scorer in a bounded family.
Learned matchers~\cite{lightglue,jamma} motivate retaining descriptors and their order exactly, since downstream computation may compare points across an entire pair.
HATC~\cite{hatc} codes visual content with keypoint metadata and corrects descriptors for a fixed keypoint pipeline. Our interface leaves future winners open: the raster must recover raw evidence even for sites not selected at encoding. FeatureZ~\cite{featurez} similarly repairs violations of a declared feature in structured volumetric data; our decoder-side object combines global cell competition with ordered exact patches.

\paragraph{Preserving discrete structure.}
TopoSZ~\cite{toposz} and MSz~\cite{msz} combine bounded errors with constraints on topological structures in scientific fields.
Our discrete object is a set of possible feature locations.
A second requirement is exact raw evidence on their overlapping neighborhoods.
In uncertain-weight matroids, testing one element at its favorable endpoint with all others at their unfavorable endpoints is established theory~\cite{fortin}.
We give the spatial specialization to make the computation explicit.
Our analysis concerns the image information implied by the resulting set, how to recover it after decoding, and what the set certifies for later changes of score.
Ranking-stability~\cite{rankstab}, slate-decision~\cite{slatecert} and fixed-branch trace~\cite{trace} analyses study sensitivity or recovery of a chosen computation, rather than raw evidence for every admissible scorer. Later patch consumers~\cite{xrefine} need their own sampling and execution checks; inliers and pose need not coincide~\cite{pose}. Cross-view repeatability~\cite{r2d2,lencdet} concerns different views; here equivalence is same-input. Updateable image-based localization such as ImLoc~\cite{imloc} retains images, depth and camera data to defer correspondence; this broader representation serves a different goal, not a same-contract codec baseline.

\section{Which pixels must survive compression?}
\label{sec:observations}
\paragraph{What a future program sees.}
Let $x$ be a grayscale image on $n$ sites, with intensities in $\{0,\ldots,255\}$.
Write $i$ for a zero-based raster index.
At error tolerance $B$, we define a common guide
\begin{equation}
q_p=\left\lfloor\frac{x_p+B}{2B+1}\right\rfloor,\qquad
G_p=\min\{255,(2B+1)q_p\}.
\label{eq:guide}
\end{equation}
The stored guide and decoded raster retain the original dimensions.
Let $I_p$ be the integer bin consistent with $q_p$, clipped to the intensity range.
Replacing $x_p$ by $G_p$ leaves the bin unchanged and moves the intensity by at most $B$.

A fixed detector proposes sites $\cand(x)$ with integer responses $a_i\geq\tau$.
It reads a set $\reads_i$ contained in a square patch $\pix_i$ of radius $r$.
For a set of sites $S$, $\reads(S)$ and $\pix(S)$ denote the corresponding unions.
We use FAST-9/16~\cite{fast} without nonmaximum suppression.
The score is the largest integer threshold passed by a contiguous arc of nine brighter or darker neighbors.
The 17 input pixels are the center and its radius-three ring.
We omit sites whose full patch crosses an image boundary.

A member of $\family$ adds a bonus
\begin{equation}
b_i=f(i,G,x|_{\pix_i})\in\{0,\ldots,D\}.
\label{eq:bonus}
\end{equation}
The function may include arbitrary fixed parameters, such as a descriptor bank supplied at query time.
It cannot inspect the list of rejected proposals.
Within each fixed cell keep the highest $a_i+b_i$, then take the best $k$ cell winners in descending order.
Ties favor smaller $i$ at both stages.
The output exposes the ordered positions and scores.
Descriptors can jointly process $G$ and the selected patches.
A matcher can combine the resulting features of multiple images.
Our family includes position-dependent functions and descriptors that return individual pixels.
These choices matter for necessity.
The sufficiency result also applies to more restricted architectures.

\paragraph{Score-first order.}
For a real score $s$ at raster position $i$, define the key
$\kappa(s,i)=(s,-i)$ and compare such keys lexicographically: larger scores
come first, and equal scores are ordered by smaller $i$.
All maxima, thresholds and inequalities between score keys below use this
total order.
When scores are integers on $n$ sites, the scalar integer $(s+1)n-i$
represents this order exactly.
This scalar representation is used only for the integer profiles;
it is not asserted for arbitrary real scores or interval endpoints.

\subsection{All sites that could be selected}
Write $\kappa_i(b)=\kappa(a_i+b,i)$ for the score key after a bonus $b$.
Set $\ell_i=\kappa_i(0)$ and $\upsilon_i=\kappa_i(D)$.
Let $M_c$ be the largest lower key $\ell_i$ among proposals in cell $c$,
and let $K$ be the $k$th largest cell maximum;
use a bottom element below every score key for an empty cell or a missing $k$th cell.
For any location $i$, define
\begin{equation}
H_i=\max\{M_{c(i)},K\},\qquad
\W(x)=\{i\in\cand(x):\upsilon_i\geq H_i\}.
\label{eq:envelope}
\end{equation}
For the integer FAST profile, $L_i=(a_i+1)n-i$ and $U_i=L_i+nD$
are the scalar images of $\ell_i$ and $\upsilon_i$, respectively,
and the zero used in a missing threshold is below every eligible integer key.

\paragraph{Lemma 1 (possible selections).}
$\W$ is exactly the union of all possible output lists, viewed as sets.
It contains the unbonused list $W_0$.
All thresholds $H_i$ can be recovered from $W_0$ and its responses alone.

\paragraph{Proof.}
Give site $i$ its maximum bonus and every other site zero.
It wins precisely when it clears its cell maximum and the global cutoff.
No other bonus vector can improve its chances.
This is the favorable-endpoint rule for a truncated partition matroid~\cite{fortin}.
The unbonused winners determine $K$.
A cell whose winner was omitted has maximum below $K$, so it cannot affect $H_i$.
When fewer than $k$ cells are occupied, all their winners are present.
\hfill$\square$

A single reduction per cell and an order statistic suffice for all probes.
A partial selection over occupied cells gives linear work in the number of proposals, apart from the detector itself.
Computing every network output on $\W$ can therefore replace a much larger scan over $\cand$.

\paragraph{Theorem 1 (observable information).}
Fix the shape, guide and profile.
Two images $x,y$ give identical outputs for every program in $\family$ if and only if
\begin{equation}
\W(x)=\W(y)=W,\qquad
x|_{\pix(W)}=y|_{\pix(W)}.
\label{eq:equiv}
\end{equation}
\paragraph{Proof.}
Every selected site is in $W$ by Lemma 1.
Discarding all sites outside $W$ leaves the selected list unchanged.
In particular, any cell contributing to the list keeps its winning site, and removing sites can only lower the other cell maxima.
On $W$, the detector reads and scorer inputs coincide, so every retained key and descriptor coincides.
Conversely, the bonus that singles out $i$ in Lemma 1 distinguishes two unequal sets.
For a shared possible site, the same bonus exposes its patch in both images.
If a pixel differs, a descriptor that returns that pixel separates the images.
\hfill$\square$

Any joint ranking restricted to the recovered table $(G,W,x|_{\pix(W)})$ also receives identical inputs.
With the same labels, random draws and numerical execution, training from this table gives identical states by induction over updates.

\subsection{A limit for detectors with unrestricted search}
\label{sec:limit}
Some constraint on future scores is essential.
Suppose a future network can take the top response over \emph{all} valid raw patches, with the same tie rule.
For any integer pattern $p$, consider the pointwise score
\begin{equation}
s_p(v)=\mathrm{ReLU}\bigl(1-\textstyle\sum_j|v_j-p_j|\bigr).
\label{eq:probe}
\end{equation}
A convolution can form both signed differences at every offset.
Two rectification stages with an intervening sum implement Eq.~\eqref{eq:probe}.
The function is translation equivariant and has finite receptive field.
For each distinct pattern present in $x$, its earliest occurrence must still score one at that location in $y$.
Thus the union of these first-occurrence patches must be exact.
This conclusion already holds for top one with a reported score.

We bound the union cheaply by retaining only the earliest occurrence of each eight-pixel signature, consisting of the four corners and four edge midpoints.
Such an occurrence must also be the earliest occurrence of its complete patch.
Repeated signatures only weaken the bound.
For $33\times33$ patches this argument forces exact values on an average of 98.56\%, 99.61\% and 99.43\% of pixels on our three test sets.
These are pixel coverage bounds for a universal requirement.
They say little about the compressibility of a particular raster.

\section{A raster that reproduces the selection}
\label{sec:codec}
A table client can read $G,W$ and the union pixels directly. A raster client must rediscover $W$ by running the detector again.

\subsection{Repairing additional candidates}
Write the guide indices, the sorted positions of $W$, and residuals for $P=\pix(W)$ in raster order.
Initialize $y$ to $G$ with $P$ restored from $x$.
Let $R$ contain the positions already restored, initially $P$.
The encoder and decoder now repeat the following operations.
\begin{enumerate}[leftmargin=*,nosep]
\item Compute $E=\W(y)\setminus W$. Stop if it is empty.
\item Form $A=\reads(E)\setminus R$. Write or read the original residuals for $A$, in raster order.
\item Restore $y|_A$ and set $R\leftarrow R\cup A$.
\end{enumerate}
Both sides infer $A$ from the same current image, so this version needs no list of repair positions.

\paragraph{Theorem 2 (finite recovery).}
The procedure terminates with Eq.~\eqref{eq:equiv}, $G(y)=G(x)$, and $\|x-y\|_\infty\le B$.
\paragraph{Proof.}
All unbonused source winners retain their scores because $W_0\subseteq W$.
Consequently every current blocking threshold is at least the corresponding source threshold.
A site in $E$ cannot have all its detector reads restored.
Otherwise it would be a source proposal with the same score, clearing the source threshold and hence belonging to $W$.
Every nonempty round therefore restores at least one new pixel.
At termination the current unbonused winners belong to $W$ and have their source responses.
Together with the preserved $W_0$ this gives identical unbonused lists and thresholds.
Every member of $W$ again clears its threshold.
All restored pixels equal $x$ and the rest equal $G$, proving the remaining claims.
\hfill$\square$
The invariant behind repair is not monotone shrinkage of extra sites: preserved source winners keep their cell maxima, so with $H_i=\max\{M_{c(i)},K\}$ the combined threshold cannot fall below its source value; an omitted cell maximum may change because the cutoff already lies above it. At termination the reconstructed unbonused winners lie in the protected set with source responses.

An alternative decoder can skip all detector calls.
The encoder records the union of all encountered extra sites in a second sorted list.
Their detector reads outside $P$ are restored in one pass.
Overlaps are charged once, and the final raster is identical.
We measure both variants.

\paragraph{Primary stream.}
We encode the guide indices with lossless JPEG-LS~\cite{jls}.
The header records dimensions, profile, mode and guide length.
Position lists use compressed gaps.
At $B=4$, residuals shifted by four are base-nine digits.
Ten digits fit in one 32-bit word.
We count complete files including every length, position list, header and padded word.
No learned weights are needed.

\paragraph{Dense selections.}
The primary stream spends 3.2 bits per restored pixel in addition to its guide, even in smooth regions.
Let $M$ cover the patch union and all subsequent repairs.
Instead encode two zero-filled planes, $U=x\mathbf{1}_M$ and $V=q\mathbf{1}_{M^c}$, with lossless JPEG XL~\cite{jxl}.
Adding $U$ to the lifted $V$ of Eq.~\eqref{eq:guide} gives exactly the repaired raster.
Since lifting maps zero to zero, no mask, site list or detector is needed at decode time.
The two planes exploit spatial prediction within each precision class.
Their boundaries still cost bits.

\subsection{Learned detection on an image pyramid}
\label{sec:pyramid}
At each fixed scale, score every valid center without a corner gate. Use the same score-first order $\kappa$ within each level. The resampling rule is fixed and each patch contains its detector reads.
Let $z_i$ be its local activation vector at any valid center of a pyramid level, with score $v^\top z_i$.
For any later readout $v'$ with $\|v'-v\|_1\leq\rho$, the score lies in
\begin{equation}
 l_i=v^\top z_i-\rho\|z_i\|_\infty,\quad
 u_i=v^\top z_i+\rho\|z_i\|_\infty .
 \label{eq:interval}
\end{equation}
More generally, add any function of the local patch clipped to $[-\rho\|z_i\|_\infty,\rho\|z_i\|_\infty]$ to the nominal score. Define the endpoint keys
\begin{equation}
\underline{\kappa}_i=\kappa(l_i,i),\qquad
\overline{\kappa}_i=\kappa(u_i,i).
\label{eq:intervalkeys}
\end{equation}
Use these keys in place of $\ell_i$ and $\upsilon_i$ in Eq.~\eqref{eq:envelope}. Use a bottom element for a missing threshold. Since the endpoint keys retain the raster index, equal scores are ordered by smaller $i$ at both endpoints. This outer set contains every possible winner. It may overestimate the set because locations share the same readout.
Every quantity in these two equations is computed in integer arithmetic: the filters, maps, readout weights and endpoints are integers, and both endpoint keys use the same index tie rule. Section~F of the supplement states the rounding, resampling and floating-point scope.

\paragraph{Proposition 3 (pyramid replay).}
At each prescribed level, lift every retained patch to all source pixels used by its resampler. Take their union and apply Theorem 2's repairs to additional outer-set sites, lifting the reads for the interval endpoints by the same rule. This recovers all ordered lists and patches for every allowed readout or bounded local correction.

\paragraph{Proof.}
For every allowed scorer, monotonicity of $\kappa$ in its score gives $\underline{\kappa}_i\preceq\kappa(s_i,i)\preceq\overline{\kappa}_i$. Any winner must clear the lower thresholds. Restoring the lifted patches fixes both endpoints there, including at all lower-key winners. Hence no blocking threshold decreases during repair relative to the source. Every additional competitive site must have a changed detector read, so each nonempty round restores a new source pixel. At termination the lower winners and thresholds coincide at every level, giving identical outer sets. Evaluating the common readout on those sets therefore suffices. \hfill$\square$

\subsection{How much information does a patch union carry?}
\label{sec:packing}
Overlaps and selection complicate a counting argument.
Arbitrarily changing a protected pixel within its bin could create an extra winner, changing the very set one wants to hold fixed.
We construct a product set of images that avoids this problem.

Fix the guide and $W$ of an image $x$ and lock the detector reads $A=\reads(W)$ to their values in $x$.
These reads determine the thresholds by Lemma 1.
This subsection concerns the integer FAST profile;
write $H_i^{\mathbb Z}$ for the integer representation of $H_i$ there.
Using the remaining intensity bins, compute an upper bound $\bar a_i$ on each possible detector response.
For a bright FAST arc, use upper neighbor values and the lower center value. Reverse the endpoints for a dark arc.
Take the maximum over arcs and polarities and subtract one.
Let $E$ consist of all $i\notin W$ for which
\begin{equation}
\bar a_i\ge\tau,\qquad \kappa(\bar a_i+D,i)\succeq H_i.
\label{eq:danger}
\end{equation}
Also lock $\reads(E)$ to its source values.
Every completion inside the bins has the same $W$.
Indeed, a site in $E$ now has its original, insufficient response.
Every other outsider is excluded by Eq.~\eqref{eq:danger}, even if the actual threshold rises.
The proof of Theorem 2 then applies.

Varying only $F=P\setminus(A\cup\reads(E))$ gives a product set of distinguishable inputs by Theorem 1.
Conditional on the guide and even the locked values, the required number of bits for a fixed-length code is at least
\begin{equation}
L(F)=\sum_{p\in F}\log_2 |I_p|.
\label{eq:bits}
\end{equation}
The same bound holds for the expected length of a prefix code under the uniform distribution on this product set.
It does not bound the length assigned to any individual photograph.
A corresponding code sends $W$ and $A$ first, then the remaining pixels of $P\cup\reads(E)$.
The decoder derives $E$ without further side information.
We compare this code to the bound on the same family in the supplement.

\subsection{When a new scoring rule exceeds the budget}
\label{sec:cert}
Once an image has been archived, we may want to apply a bonus larger than $D$.
Consider a specified nonnegative integer map $b'_i$ computed from $G$.
A certificate should use only the reconstructed image, since the original may no longer exist.

For this integer profile, recompute $W$ and the scalar threshold $H_i^{\mathbb Z}$ from $y$.
We know every pixel of $P$ exactly.
Let $Q$ be the proposals whose entire patch lies in $P$, including any such proposals outside $W$.
For each other site, bound the response using the known pixels and the bins elsewhere.
There is more information in the absence of that site from $W$.
Any eligible outsider satisfied $(a_i+1+D)n-i<H_i^{\mathbb Z}$.
Thus a valid upper response conditional on eligibility is
\begin{equation}
\widehat a_i=\min\left\{\bar a_i,
\left\lfloor\frac{H_i^{\mathbb Z}-1+i}{n}\right\rfloor-1-D\right\}.
\label{eq:cap}
\end{equation}
The strict inequality accounts for raster ties.
Discard sites with $\widehat a_i<\tau$.
For the rest, form upper keys $(\widehat a_i+1+b'_i)n-i$.
Rank these keys together with the exact updated keys on $Q$.

\paragraph{Proposition 4 (safe subset).}
Every selected member of $Q$ in this pessimistic ranking is selected with its reported score and patch in every consistent source.
If no outsider is selected, the complete ordered result is certified.
\paragraph{Proof.}
Relative to this ranking, any consistent source only lowers or removes outside competitors.
A winning known cell stays won, and no competing cell maximum increases.
The relative order of surviving known sites is fixed.
If all winners are known, no outside key can enter the list.
\hfill$\square$

A subset certificate does not by itself certify absolute ranks, a joint descriptor, or a nearest-neighbor match.
Those can depend on missing sites.
The same test works with an independently proved upper bound on each unknown bonus.
It need not assume that the upper endpoints can occur simultaneously.

\section{Revisiting a frame with a later query}
\label{sec:ref}
A stored frame may already have been paired with a new query; we want a fixed-size list of features corresponding to that query, but the encoder has no access to it.
Compute the unbonused list and hold the descriptors fixed.
For each archived candidate let $d_1,d_2$ be its two smallest Euclidean descriptor distances to that query list, and repurpose the nearest-neighbor ratio test~\cite{sift} as a bonus \emph{before} selection:
\begin{equation}
b_i = D\,\mathbf{1}\{d_1 < 0.8\,d_2\}.
\label{eq:reference}
\end{equation}
For fewer than two query points the bonus is zero.
The target descriptor is computed from its own patch, so for each fixed query this is a member of Eq.~\eqref{eq:bonus}.
The final matcher still uses mutual nearest neighbors without ratio filtering.
We can also rescore both images against the other's unbonused list without circular dependence, which requires descriptors at all possible sites and additional query-time distances.
We designed this experiment after seeing the modest gains of single-image rescoring and report it separately; the supplementary material gives the full exploratory protocol.
\section{Experiments}
\label{sec:experiment}
\paragraph{Protocol.}
The first 100 KITTI 2015 training scenes supply 200 development views~\cite{kitti}. Testing uses the remaining 100 stereo pairs, all 27 ETH3D two-view training pairs~\cite{eth} and 116 HPatches sequences~\cite{hp} (first view against five others), totaling 950 views and 707 pairs.
Some images were used in earlier experiments.
We hashed the primary packets before fitting the patch models.
We set $B=4,D=8,\tau=20,r=16,k=256$ with $16\times16$ cells anchored at the origin. We average complete file bits per pixel (bpp) over grayscale images. External models and labels are shared.

\begin{table}[t]
\centering
\caption{\textbf{Storage on held views.} Rates in bpp.
The last two rows describe the additional evidence in the primary stream.
Exact replay, explicit repairs and both lossless files preserve all specified observations by construction.}
\label{tab:rate}
\small
\begin{tabular}{@{}lrrr@{}}
\toprule
 & KITTI & ETH3D & HPatches\\
\midrule
Lossless JPEG-LS & 3.554 & 3.104 & 3.755\\
Lossless JPEG XL & 3.335 & 2.931 & 3.575\\
JPEG-LS, error four & 1.326 & 1.093 & 1.377\\
Guide only & 1.347 & 1.120 & 1.432\\
\midrule
Fixed points ($D=0$) & 2.262 & 2.127 & 2.160\\
Protected patches only & 2.399 & 2.301 & 2.358\\
Exact replay ($D=8$) & \textbf{2.399} & \textbf{2.301} & \textbf{2.358}\\
Explicit repairs & 2.400 & 2.302 & 2.359\\
\midrule
Protected area (\%) & 32.35 & 36.12 & 28.46\\
Repair bytes per view & 22.9 & 32.5 & 78.9\\
\bottomrule
\end{tabular}
\end{table}

\begin{figure*}[t]
\centering
\includegraphics[width=.99\textwidth]{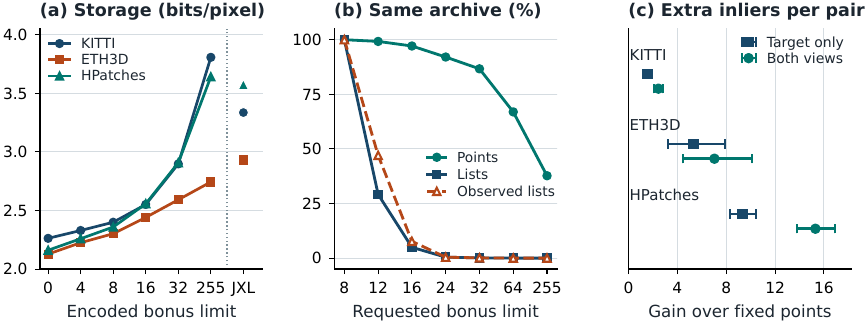}
\caption{\textbf{Storage and future use.}
(a) Larger bonuses make more sites competitive, increasing the rate. JXL denotes lossless JPEG XL.
(b) On the same $D=8$ archive we increase the scale of a guide-dependent bonus.
Point membership and complete lists have different denominators and very different certificate coverage.
Observed lists require equality of order, scores and input patches.
(c) Query-conditioned selection with HardNet. Bars show paired 95\% scene bootstrap intervals for the gain in verified matches at three pixels. Horizontal coordinates in (a,b) index the tested settings.}
\label{fig:frontier}
\end{figure*}

\subsection{What does future selection cost?}
Table~\ref{tab:rate} compares the primary archive to lossless JPEG XL~\cite{jxl} at effort 7, JPEG-LS and several controls.
Compared with fixing the original keypoints, allowing a bonus up to eight costs 0.137, 0.174 and 0.198 bpp.
The mean rates are respectively 28.1\%, 21.5\% and 34.0\% lower than lossless JPEG XL.
The archive is smaller on 920 images and larger on 30, all from HPatches.
For large bonuses its rate can exceed lossless storage even on average (Fig.~\ref{fig:frontier}a).
A global top-$k$ rule without cell quotas reduces the rate to 1.915, 1.643 and 1.943 bpp, at the cost of changing the feature distribution.

Restoring only the patches of $W$ leaves extra possible sites in 837 of 950 images.
Repairs cost under 80 bytes per image on average for each set and take at most two rounds.
Sending repair locations explicitly adds under 0.001 bpp on average and speeds decoding (supplement).

\paragraph{Same-contract coding baseline.}
On the 950-view test set we recode the same guide, protected set and exact reconstruction as a full guide plus sparse protected residuals ($x_p-\operatorname{lift}(q)_p+B+1$ on protected pixels, zero outside; same JPEG XL setting and 47-byte header). All decoded rasters, guides and masks agree with PYR1. The JXL/JXL baseline averages 2.769 bpp versus 2.525 for PYR1 (8.80\% fewer mean bpp, 7.75\% fewer total bytes); PYR1 is smaller on 946 of 950 views, the four exceptions losing by 0.39--1.78\%. For frozen primary files, a guide-plus-sparse residual of $y-\operatorname{lift}(q)$ where nonzero (26.5\% of pixels) gives 2.173 bpp versus 2.364 for primary, smaller on 944 of 950 views and 8.76\% fewer total bytes; a masked two-plane variant is larger (2.754). Direct final-raster coding gives 2.383 bpp for primary and 2.756 for PYR1; masked residuals lose on PYR1. Thus same-contract baselines are mixed and this is not general optimality; details are in the supplement.

\paragraph{Tighter shared-readout certificates and independent decoders.} On 100 stratified held views enumerating all 265,729 weights, pointwise outer sets are conservative at every level; exact-support PYR1 lowers mean bpp from 2.4453 to 2.1947 (10.21\% average paired saving, 95\% CI 9.2--11.2\%; 12.34\% fewer total bytes), improves all 100 files (2.78--28.13\%), and reduces native mask coverage from 51.5\% to 40.9\%, while decoded rasters still certify all allowable weights. The prototype averages 45.0 s per view versus 2.18 s for the outer archive; median repair is one round, 99 of 100 views need at most four, and one difficult view is detailed in the supplement. Independent pure-Python decoders of both integer profiles pass 11 conformance vectors in four environments, including ARM64 Linux (supplement).
Table~\ref{tab:profiles} identifies the file, detector profile, protected payload, bitstream and evaluation set behind each headline rate.

\begin{table*}[t]
\centering\footnotesize\setlength{\tabcolsep}{4pt}
\caption{\textbf{Which file and profile each headline rate refers to.} Mean complete-file bits per grayscale pixel (bpp), averaged per view. Rows differ in detector, payload, codec or evaluation subset and are not paired comparisons between rows. Primary rows use the FAST detector (Table~\ref{tab:rate}); PYR1 rows use the dense CNN at three levels (Sec.~\ref{sec:pyramid}). The last three rows use a 50-view subsample at a common 256-point cap and must not be compared with the 950-view means.}
\label{tab:profiles}
\begin{tabular}{@{}>{\raggedright\arraybackslash}p{1.9cm}>{\raggedright\arraybackslash}p{3.65cm}>{\raggedright\arraybackslash}p{2.7cm}>{\raggedright\arraybackslash}p{0.7cm}>{\raggedright\arraybackslash}p{1.95cm}>{\raggedright\arraybackslash}p{2.9cm}@{}}
\toprule
Profile & Client interface and protected payload & Bitstream & Views & bpp & Headline comparison\\
\midrule
Primary FAST, $D=8$ & Raster re-detection; guide, protected residuals on possible patches and repairs & JPEG-LS guide and base-nine residual words & 950 & 2.399/ 2.301/ 2.358 & Saves 28.1/21.5/34.0\% vs.\ XL; a guide+sparse-residual baseline then uses 8.06\% fewer mean bpp\\[2pt]
PYR1 full, $\rho=8$ & Raster re-detection at three scales; two planes hold protected raw pixels and the refined guide; no site list & Two lossless JPEG XL planes, 47-byte header & 950 & 2.525 & 8.80\% fewer mean bpp than JXL/JXL guide+residual (2.769); saves 25.4/24.2/28.4\% vs.\ lossless XL\\[2pt]
PYR1 fixed, $\rho=0$ & Three-level dense CNN, nominal readout fixed; refitted-head replay 1/50 & Two JPEG XL planes & 50 & 2.252 & 34.7\% vs.\ XL; isolates the cost of allowing readout changes\\[2pt]
PYR1 adjustable, $\rho=8$ & Three-level dense CNN, readout may change within $\ell_1$ radius 8; refitted-head replay 50/50 & Two JPEG XL planes & 50 & 2.491 & 27.8\% vs.\ XL\\[2pt]
Joint, $\rho=8$ & One raster for FAST, the three-level CNN and guide XFeat detection; support audit 50/50 & Two JPEG XL planes plus 36-byte profile tag & 50 & 2.733 & 20.8\% vs.\ XL\\
\bottomrule
\end{tabular}
\end{table*}

\paragraph{What a fixed list misses.}
Let $s_i$ be the product of XFeat keypoint confidence and reliability on the guide before suppression~\cite{xfeat,xfeatrepo}.
For bonuses $\operatorname{round}(8s_i/(s_i+0.01))$ the fixed-point archive reproduces order, scores and patches in only four of 950 views, versus all 950 at $D=8$.

\subsection{Can later models train and run on the archive?}
\label{sec:networks}
\paragraph{Training after encoding.}
Each raster supplies a separate training cache (excluded from file sizes). Models read offsets $-16$ through $15$ and train on 3,907 stereo correspondences, 2,472 negatives and self-pairs from 92,501 development patches. A compact CNN, compact transformer, and patch adaptations of ResNet-50, ResNet-101~\cite{resnet}, ViT-S/4 and ViT-B/4~\cite{vit} each predict a normalized 64-vector and a reliability logit $h_i$; the bonus is $\operatorname{round}(8\,\operatorname{sigmoid}(h_i))$. Each architecture is trained twice from the same initialization, once per cache: small models take 820 CPU updates and larger ones 2,952 updates on one RTX 4090 with mixed precision; the last checkpoint is evaluated. We check per-step inputs, gradients, weights, losses, gradient norms, per-epoch state hashes, and inference outputs, order, scores, descriptors, matches and distances. HardNet Liberty and guide-XFeat are controls; we use exhaustive mutual nearest neighbors and a separate XFeat LighterGlue test~\cite{hardnet,lightglue,xfeatrepo} (supplement).

\paragraph{Accuracy.}
We count matches within three pixels of the forward ground-truth projection per pair.
Only non-occluded left points with valid disparity can contribute on the stereo sets.
We also report precision among labeled matches.
For HPatches we additionally estimate a homography by RANSAC and test whether the mean error at the four image corners is at most three pixels.
We resample 10,000 paired sets of scenes, keeping each sequence together.
Intervals describe scene variability at a single seed and are unadjusted for multiple comparisons.

\begin{table}[t]
\centering
\caption{\textbf{Replay and accuracy.} Mean verified matches per pair at three pixels.
MNN is used except in the last row. Parameter counts (millions) refer to our patch models.
All listed programs reproduce every tested feature list and match when recomputed from the archive.}
\label{tab:models}
\small
\begin{tabular}{@{}lrrrr@{}}
\toprule
Program & M & KITTI & ETH3D & HPatches\\
\midrule
Compact CNN & 0.15 & 22.70 & 45.11 & 61.37\\
Compact ViT & 0.15 & 22.56 & 45.48 & 60.65\\
\gpurender
\midrule
HardNet & -- & 23.05 & 46.26 & 74.57\\
XFeat & -- & 22.90 & 46.85 & 78.30\\
XFeat + LighterGlue & -- & 23.09 & 47.33 & 81.89\\
\bottomrule
\end{tabular}
\end{table}

All recorded training checks agree. Inference reproduces all 950 views and 707 pairs (Table~\ref{tab:models}).
Under the same schedule, neither larger model improves mean inliers on any set.
On HPatches, ResNet-101 changes the count by $-0.22$ $[-0.59,0.15]$ relative to ResNet-50 and ViT-B/4 by $-0.50$ $[-0.86,-0.15]$ relative to ViT-S/4.
We keep batches fixed: rebatching changed CNN descriptor components by up to $2.39\times10^{-7}$ (supplement).

\section{Storage and computation at query time}
\label{sec:discussion}
Capped JPEG XL gives 89.17 vs 89.36 inliers, 28/707 complete results; ours is 707. Its HPatches homography successes rise 365$\to$373, but 23 successes fail and 31 failures succeed. Across 10 RANSAC seeds these 54 flips are identical; median corner-error change is 2.18\,px (IQR 1.56--2.76) vs 0.31\,px otherwise (threshold sweeps: supplement). Our archive preserves all 580 decisions.

\paragraph{Query clients.}
On 707 pairs with the same HardNet descriptor and matcher, median latency (ms) is 224 for a direct table, 253 explicit repair, 293 implicit repair and 318 direct raster; descriptors take 65--87\% and peak working sets are 1.67--1.74\,GiB. Explicit repair adds 0.06\% bytes at near-table speed; table access needs stored $W$ (supplement).

\paragraph{Trained revisions.} These test the PYR1 shared integer readout at $\rho=8$, not the FAST bonus budget $D$: zero-delta means the frozen archive alone reproduces every selected ID and integer score of the new model, with no clipping and no extra raw pixels. Across 32 independently trained nonlinear local scorers (six held views each; 192 cases; up to 88.5M parameters), all IDs and scores match exactly: 153 are zero-delta; 39 need only a model-specific delta of at most 9,258 pixels (1.90\%) and 8,945 bytes. Every total size (base plus delta) remains below lossless JPEG XL, with mean saving 27.35\% per view and minimum 12.04\%. Large deep MLPs and residual CNNs up to 88.5M parameters stay zero-delta; radius-17 dilated CNNs need the delta because their evidence exceeds the archived radius 16 (supplement).

\section{Conclusion}
Exact replay preserves what possible winners need---raw patches for bounded FAST rescoring or outer sets for dense readouts---and finite repair realizes them on a raster. Repeatability, not coding superiority, is the contribution.
{\footnotesize\bibliographystyle{ieeenat_fullname}\bibliography{refs,transfer}}
\end{document}


\maketitle
\section{Observation model and implementation}
\label{sec:notation}
We give implementation details, a second reconstruction using only guide-dependent locations, and quantitative checks of the counting argument.
The evaluation section specifies the paired runs, geometry and query experiment.
The last section reports tests outside the guaranteed family.
All coordinates index the native grayscale array. The first pixel has index zero.

\subsection{Candidate scores and ties}
Let $N_i$ be the sixteen pixels on the FAST ring~\cite{fast} and let $\mathcal A_i$ be its sixteen circular arcs of length nine.
We use the integer response
\begin{align}
C_i^+ &= \max_{A\in\mathcal A_i}\min_{p\in A} x_p-x_i, \\
C_i^- &= x_i-\min_{A\in\mathcal A_i}\max_{p\in A} x_p,\\
a_i &= \max(C_i^+,C_i^-)-1.
\end{align}
A site is proposed if $a_i\ge20$ and its patch is valid.
The subtraction accounts for a strict threshold.
Our code runs the unsuppressed OpenCV FAST-9/16 detector and recomputes the integer response from the ring samples.
The portable evaluation cache checks the response again with a sliding window over the circular sequence.

For integer FAST responses on $n$ pixels and $0\le i<n$, the scalar keys $(a_i+1)n-i$ represent the score-first order: larger scores come first, and equal scores prefer smaller raster positions. They are not used as a scalar encoding of general real-valued endpoint keys.
All eligible keys exceed zero.
For an image narrower than an integral number of cells, the last cell in a row is truncated at the boundary.
Given width $w$ we index a cell by
\begin{equation}
c(u,v)=\lfloor v/16\rfloor\,\lceil w/16\rceil+\lfloor u/16\rfloor.
\end{equation}
Let $H_i^{\mathbb Z}$ denote the scalar integer image of the maximum of the lower-key cell winner and the $k$th lower-key cell maximum, as in the paper.
The minimum bonus needed to make $i$ selectable is
\begin{equation}
d_i^\star=\max\{0,\lceil (H_i^{\mathbb Z}-L_i)/n \rceil\}.
\end{equation}
This gives nested sets $\W$ for all $D$ from one reduction.
For the global top-$k$ control, every site occupies its own cell.
The local constraint is then vacuous.
For an empty candidate set we return an empty list.

The probe that gives one position bonus $D$ and all others zero belongs to the admissible family.
The existence of these probes is why the possible set is exact.
A family restricted to one fixed, shared convolutional scoring function may have a smaller set of attainable outcomes.
Likewise, pixel-returning descriptors establish necessity for the broad family.
A single quantized descriptor may ignore some of those differences.

\subsection{Conservative locations from the guide}
For completeness, let $\ell_p,u_p$ be the endpoints of intensity bin $I_p$.
Set both endpoints to the original intensity at known pixels.
Replacing the neighbors by their lower endpoints and the center by its upper endpoint gives a lower bound for $C_i^+$.
Reversing these choices gives an upper bound.
For $C_i^-$ reverse the choices again.
Combining the bounds as in the response formula yields $a_i^-,a_i^+$.
They need only bound each site separately.

The implementation first scans the guide at threshold $\tau-2B$.
An eligible source arc has contrast at least $\tau+1$ at every member.
Quantizing the center and each neighbor reduces each contrast by at most $2B$.
Therefore the relaxed guide scan is complete, even at intensity endpoints.
Keep all sites with $a_i^+\ge\tau$.
Compute $H_i^-$ from the lower responses of sites with $a_i^-\ge\tau$.
Define
\begin{equation}
V=\{i:a_i^+\ge\tau,\ (a_i^++1+D)n-i\ge H_i^-\}.
\end{equation}
Every compatible raster $z$ satisfies $\W(z)\subseteq V$.
Indeed, its local and global thresholds are at least $H_i^-$, and its keys satisfy the individual upper bounds.
The containment can be strict because several overlapping rings cannot necessarily attain their favorable endpoints at once.

This observation gives two position-free streams.
The first restores all patches in $\pix(V)$.
The second first restores only $\reads(V)$.
The intermediate raster has the original responses on $V$.
Both possible sets are contained in $V$, so restricting the ranking to $V$ gives the same output for every position probe on both images.
This recovers $W$.
Restore the remaining pixels of $\pix(W)$.
The completed raster is still consistent with the guide and leaves every detector read on $V$ intact, so the argument continues to hold.
Neither variant requires transmitting the locations in $V$.

\subsection{Counting and upper constructions}
\begin{table}[t]
\centering
\caption{Complete rates and conditional packing bounds in bpp. Bounds apply to the constructed families of completions.}
\label{tab:packing}
\small
\begin{tabular}{@{}lrrr@{}}
\toprule
Stream or bound & KITTI & ETH3D & HPatches\\
\midrule
Guide indices + header &1.347&1.120&1.432\\
All patches in $V$ &2.665&2.816&2.806\\
Reads first &2.392&2.308&2.368\\
Iterative repairs &2.399&2.301&2.358\\
Explicit repairs &2.400&2.302&2.359\\
One-pass counting code &2.402&2.319&2.371\\
\midrule
One-pass less guide &1.055&1.199&0.939\\
Lower bound, locked reads &0.949&0.985&0.808\\
Lower bound, fixed exterior &0.949&0.986&0.809\\
Lower bound, fixed $D=0$ &0.126&0.149&0.176\\
\bottomrule
\end{tabular}
\end{table}

Table~\ref{tab:packing} includes the one-pass construction from the paper.
Given $G$ and $W$, let $A=\reads(W)$.
Lock these samples. Let $E$ consist of potential new entrants after conditioning on $A$.
The decoder knows $E$ once it reads $A$.
The code then sends the pixels of $(\pix(W)\cup\reads(E))\setminus A$.
Consequently its length is constant over completions sharing the guide, $W$ and locked values, even though its residual words change.
Across the three sets the locked-read packing bounds are approximately 90\%, 82\% and 86\% of the corresponding mean costs above the guide.
This is a ratio of mean rates for constructed families. It is neither a pointwise redundancy bound nor a claim of optimality for the natural image distribution.

\paragraph{Two stronger conditioning choices.}
Start with a variable region $S\subseteq\pix(W)\setminus A$.
Fix all pixels outside $S$.
After computing the threatening sites under these tighter bins, remove all their detector reads from $S$.
Fix those reads as well.
The remaining pixels vary independently without changing $W$.
For the fixed-exterior row we take $S=\pix(W)\setminus A$.
For the final row we also remove $\pix(W_0)$ before computing threats.
Then all completions agree on the zero-bonus winners, their scores, and their full patches.
The last row thus measures the number of additional bits that can be necessary to distinguish inputs that agree on the static observations.
It does not lower-bound the difference in length of two separately implemented image files.

\subsection{Byte accounting}
The primary file begins with a 21-byte header.
In order it stores four signature bytes, 16-bit height and width, 8-bit $B$ and $r$, 16-bit cell width and $k$, 8-bit $D$, threshold and mode, and a 32-bit guide length.
These fields are big endian.
The guide stream contains the quantizer indices in a lossless JPEG-LS raster~\cite{jls}.
Each position list begins with a four-byte length followed by zlib level-6 compression of little-endian unsigned 32-bit differences in increasing raster order, with initial predecessor zero.
Pixels of a mask are read in raster order.
The first digit in each word is least significant.
The last word of each block is zero padded.

The explicit-repair variant sends a second list of distinct intruding centers, including an encoded empty list when necessary.
It sends the required union of reads outside the initial support in a single block.
For $B=4$ each block of $m$ pixels costs $4\lceil m/10\rceil$ bytes.
The one-pass construction uses a separate signature with the same header size.
The static files repeat the entire encoding procedure with $D=0$.
The patch-only control truncates the primary representation before repairs.

\paragraph{Optional storage policy.}
We separately tested a file chooser that compares the explicit-repair file with lossless JPEG XL~\cite{jxl} at effort 7 and retains the smaller stream, breaking ties in favor of lossless storage.
Their signatures are disjoint.
The decoder uses the standard profile on either branch.
We regenerated both streams, checked their recorded digests and verified the guide, sites, scores and all protected pixels on every test frame.
The chooser used JPEG XL on 30 frames and explicit repairs on 920.
Its total size was 199,445,301 bytes.
The frozen primary files total 199,617,801 bytes versus 323,652,549 lossless JPEG XL bytes.
Total byte reductions weight large images more heavily than the mean bpp reductions in the paper.
The chooser requires two trial encodes and was not used for the primary analysis.

\section{Downstream evaluations}
\label{sec:evaluation}
\subsection{Splits and independent inputs}
We decoded the source frames to BGR with OpenCV and converted them to 8-bit grayscale.
We used training-set stereo imagery with public geometry, with no access to hidden test labels.
For KITTI 2015~\cite{kitti} we use left and right color images at time 10, scenes 000000--000099 for fitting and 000100--000199 for held evaluation.
For ETH3D~\cite{eth} we use all 27 training scenes with left-image non-occlusion masks.
For HPatches~\cite{hp} we use images 1 through 6 and the supplied first-to-other homographies at the original dimensions.
We found no exact image digest shared between training and held evaluation.

The model-independent writer produced files for all 1,150 frames.
A manifest records the exact versions of the encoding sources, profile and file tables.
Each row records the original image, guide, packet, decoded raster and possible-set digests.
These hashes provide local consistency checks. They do not supply an independently timestamped commitment.
Our experimental stages were as follows.
\begin{enumerate}[leftmargin=*,nosep]
\item Encode and inspect the raster invariants before fitting models in this study.
\item Fit compact patch models and test pretrained descriptors, the guide bonus, the alternative files, and a learned matcher.
\item Add a detector without the proposal gate, then larger patch architectures using an offline export of the frozen observations.
\item After inspecting single-image rescoring and the first ResNet-50 results, test query-conditioned ranking. After that, add the unrelated-query, storage and descriptor controls.
\end{enumerate}
Thus the later applications use held images for evaluation but are exploratory analyses of a repeatedly inspected benchmark.
Neither the original files nor the reported checkpoint rule changed during this process.

For each of the two inputs we independently extract all proposals, recompute their scores and possible sets, and gather the union of required raw pixels in raster order.
A cache for the larger networks stores delta-coded locations, responses, support samples and external supervision separately for the two sides.
The export checks against the images, and the portable loader reconstructs $W$ from the full list for each side independently.
It reconstructs $33\times33$ patches, recomputes their detector responses and checks their stored evidence hashes.
The full proposal sets can differ.
Only their possible subsets and the required inputs must agree.
The reference for replay is the same model on the source, with the same order of operations.
The portable cache cannot verify errors on uncovered background pixels by itself.

\subsection{Training examples and objectives}
We project each possible point of the left training view with valid non-occluded disparity into the right view.
Among the projected left and possible right points, retain mutually nearest pairs within three pixels.
For the negative reliability pool, require a valid projection with no right neighbor within three pixels.
This gives 3,907 positives and 2,472 negative left points.
The self-supervised bank contains all 92,501 possible patches across the 200 development views.
Both paths use identical externally supplied disparities.
Image compression neither provides nor encodes those labels.

From each protected patch we take the $32\times32$ crop with offsets $-16,\ldots,15$ on each axis.
Normalize with the patch mean and population standard deviation plus two gray levels.
For a positive pair the horizontal flip is shared.
The remaining transformations independently sample a rotation in $[-0.17,0.17]$ radians, scale in $[0.86,1.10]$, two translations in $[-0.0525,0.0525]$ in normalized grid coordinates, and additive Gaussian noise of standard deviation 0.04.
The sampler is bilinear with reflected padding.

Let $m$ be the number of labeled pairs and $s$ the number of self pairs in an update.
For normalized descriptors $u_i,v_i$ of the two groups of $m+s$ inputs define $Z_{ij}=u_i^\top v_j/0.08$.
Our descriptor loss averages row-wise and column-wise cross entropies with the diagonal as label.
A binary cross-entropy term of weight 0.5 uses the $m$ left positives and $m$ independently drawn negative sites.
Self pairs have no reliability label.
Each epoch visits the positive stereo pairs once, in a shuffled order.
All experiments use seed 43173 and the final checkpoint.
Repeated paired runs check computational equality and do not measure variation over training seeds.

\paragraph{Compact models.}
The CNN uses five $3\times3$ layers with channel counts 16, 24, 32, 48 and 48, and strides 2, 1, 2, 2 and 1.
Each layer uses four-group normalization and GELU.
The transformer projects sixteen non-overlapping $8\times8$ blocks to width 48 and adds learned positions.
It has two four-head pre-normalized blocks with a feed-forward width of 96.
Both flatten 768 values, project to 128, and predict a normalized descriptor of dimension 64 and a scalar.
The models use 152,481 and 148,977 trainable parameters, respectively.
We use AdamW, a one-cycle cosine schedule with a 10\% rising phase, peak learning rate 0.0015, weight decay 0.001, $m=s=96$ and 20 epochs.
We hash the actual augmented tensor, every parameter gradient and the updated state at each of the 820 steps.

\paragraph{Larger models.}
We use one-channel patch adaptations of ResNets~\cite{resnet} and vision transformers~\cite{vit}.
The two residual networks use a $3\times3$ stride-one stem and no initial pooling.
Their bottleneck stage counts are $(3,4,6,3)$ and $(3,4,23,3)$ with inner widths $(64,128,256,512)$.
The ViTs form $8\times8$ token grids with $4\times4$ patch projections, 12 pre-normalized transformer blocks and a feed-forward expansion of four.
Widths are 384 and 768 with 6 and 12 heads, respectively.
For all four models a spatial projection to 128 channels and $2\times2$ block means produce 512 values, followed by a 256-unit hidden layer with normalization and GELU.
The heads output a normalized 64-vector and scalar.

We use AdamW with 8\% linear warmup, peak learning rate 0.0006, cosine decay to 2\% of peak, weight decay 0.01 and gradient norm clipping at 2.
Here $m=32$, $s=80$, reducing the last batch of each epoch proportionally.
Training lasts 24 epochs of 123 updates each.
The models train from scratch on an RTX 4090 with PyTorch 2.8.0, CUDA 12.8, deterministic algorithms, TF32 disabled and bfloat16 autocast.
Evaluation uses float32.
For every update we compare loss components, learning rates and gradient norms, then compare parameter and buffer hashes after each epoch.
Individual GPU gradient tensors are not hashed.
We reload each final state before evaluation and independently verify the downloaded tensor hashes and module shapes.

\begin{table*}[t]
\centering
\caption{Paired training and inference for the four larger models. For each dataset, $0$ and $8$ use the same network and vary only the bonus. Values are mean inliers per pair. The last two columns report the total number of replaced points at $D=8$ and the peak allocated device memory of the archive-side training process.}
\label{tab:gpu}
\small
\begin{tabular}{@{}lrrrrrrrrr@{}}
\toprule
& & \multicolumn{2}{c}{KITTI}&\multicolumn{2}{c}{ETH3D}&\multicolumn{2}{c}{HPatches}&\multicolumn{2}{c}{Other measurements}\\
\cmidrule(lr){3-4}\cmidrule(lr){5-6}\cmidrule(lr){7-8}\cmidrule(l){9-10}
Model & Parameters & $0$ & $8$ & $0$ & $8$ & $0$ & $8$ & Replaced & GiB \\
\midrule
\gpudetail
\bottomrule
\end{tabular}
\end{table*}

\begin{table*}[t]
\centering
\caption{Within-family scale changes, larger minus smaller, at $D=8$. Each entry is the paired difference in inliers per image pair with a 95\% scene bootstrap interval. The last two rows split HPatches by condition. The intervals do not cover variation from initialization or training schedules.}
\label{tab:scale}
\small
\begin{tabular}{@{}lrr@{}}
\toprule
Dataset & ResNet-101 minus ResNet-50 & ViT-B/4 minus ViT-S/4\\
\midrule
\gpudifference
\bottomrule
\end{tabular}
\end{table*}

\subsection{Matching and scoring}
Table~\ref{tab:gpu} reports the effect of the reliability head at fixed weights.
Table~\ref{tab:scale} compares the four larger patch models under the same data and schedule.
Under this training schedule the larger models give slightly fewer inliers on average in all three datasets. For ViT-B/4 the HPatches difference is concentrated in the illumination subset. The viewpoint estimate is close to zero. With one seed these splits are descriptive.
Neither the number of distinct stereo scenes nor the pool of labeled positives increases with width.
Also, the computation here concerns individual patches.
Counts in a comparison of complete sparse and dense matchers such as JamMa~\cite{jamma} cover different components and input sizes.

The descriptor-only matcher uses Euclidean mutual nearest neighbors and the first minimum in list order.
The CPU programs use OpenCV float32 brute force.
The portable evaluation computes squared distances in NumPy float64 from the float32 descriptors to avoid an OpenCV dependency.
No comparison equates the bits produced by the two implementations.
For the XFeat control we sample descriptors on the shared guide at the program positions, using the pretrained single-scale implementation~\cite{xfeat,xfeatrepo}.
We evaluate MNN and a separate learned attention matcher with its own confidence threshold of 0.1~\cite{lightglue,xfeatrepo}.
The latter receives both feature sets together.
Its result is covered only when the complete input sets and associated metadata are identical.

We report the number of matches whose projected endpoint is within three pixels of the right or target coordinate.
The left image supplies non-occluded disparity for KITTI (scaled by $1/256$) and ETH3D (PFM plus the non-occluded mask).
For subpixel native locations, disparity is read at the nearest integer location and subtracted from the floating-point coordinate.
Unlabeled matches contribute to neither the inlier count nor the denominator of labeled precision.
The latter pools verified matches over all labeled matches.
All HPatches matches are included under the given homography.
A separate two-dimensional homography is estimated using OpenCV RANSAC with threshold three, 2,000 iterations, confidence 0.995 and seed 43173.
A fit with fewer than four matches or a singular estimate is a failure.
The transfer error for this endpoint is the arithmetic mean over the four image corners.

For each contrast, subtract the reference count on each pair, then average the differences within scene.
Draw the same number of scenes with replacement and take the sample mean.
We report the 0.025 and 0.975 quantiles of 10,000 replicates with seed 43173.
This keeps all five transformations in a given HPatches sequence together.
Each stereo scene contributes a single pair.
Viewpoint and illumination subsets are disjoint.
We give unadjusted intervals as measures of sampling uncertainty for the stated models.

\subsection{Details of the later-query experiment}
\begin{table*}[t]
\centering
\caption{HardNet~\cite{hardnet} features under delayed query conditioning. The precision column refers to matches with valid labels. Inlier differences and 95\% intervals compare each row to the fixed list on the same pairs.}
\label{tab:ref}
\small
\begin{tabular}{@{}llrrrrrr@{}}
\toprule
Data & Rescore & Replaced target & Matches & Labeled & Inliers & Precision (\%) & Gain [95\% interval]\\
\midrule
\refdetail
\bottomrule
\end{tabular}
\end{table*}

\begin{table*}[t]
\centering
\caption{Using the same query rule on two other representations. Each descriptor model is trained once on each input branch. The same weights are used for all three columns of a given model. The trained reliability heads are disabled in this experiment.}
\label{tab:others}
\small
\begin{tabular}{@{}lrrrrrr@{}}
\toprule
& \multicolumn{3}{c}{Compact CNN}&\multicolumn{3}{c}{Compact transformer}\\
\cmidrule(lr){2-4}\cmidrule(l){5-7}
Dataset & Fixed & Target & Both & Fixed & Target & Both\\
\midrule
\otherdetail
\bottomrule
\end{tabular}
\end{table*}

For HardNet we standardize each input separately using the mean and sample standard deviation of the crop scaled to $[0,1]$, adding $10^{-6}$ to the denominator.
A position earns eight points only when its nearest descriptor distance is strictly below 0.8 times its second nearest distance.
As in the main paper, the idea comes from Lowe's ratio test~\cite{sift}.
Here we use it to change which keypoints are submitted to an unchanged matcher.
A score tie after adding the bonus follows the same index rule as before.
In the symmetric condition both sides query their partner's fixed list.
No correspondence label, homography or disparity enters this process.
We evaluate and compare both branches independently.

Table~\ref{tab:ref} shows the corresponding changes in match counts, annotation coverage and precision.
On HPatches, two-sided rescoring raises the count from 74.70 to 90.00 inliers per pair, a gain of 15.30 $[13.77,16.90]$.
Homography success changes by 1.21 percentage points with interval $[-1.38,3.79]$.
The change in the number of verifiable matches should not be read as independent evidence of improved registration.
Table~\ref{tab:others} tests dependence on the descriptor.
The same rule improves the mean inlier count in every compact-model group shown.

\paragraph{Negative and storage controls.}
We use the first image of the next held scene, cyclically in the dataset order, solely to assign bonuses on the target side.
The original query remains the one used for final matching.
For storage alternatives we substitute the target raster only and recompute its proposals, patches, nearest-neighbor tests, ranking and final matching.
On the fixed-point archive, 197 of 707 pairs have exactly the same set of matched coordinate tuples as the original query-conditioned run.
Only 39 reproduce all target features and matches.
The corresponding counts are 28 and 28 for capped JPEG XL and zero and zero for near-lossless JPEG-LS.
The primary archive gives 707 and 707.
This stricter metric includes all selected descriptors, even those that do not participate in a match.

\section{Transfer and alternative uses of the patch table}
\label{sec:more}
\begin{table*}[t]
\centering
\caption{Target-only ranking with an unbonused HardNet query. The first five numerical columns give inliers per pair for the five uses of the same target descriptors. All includes every possible target site. Points shows the mean size of this list. The last two columns give gains over Fixed with 95\% intervals from resampling physical scenes. The two Middlebury groups are additional evaluations and are excluded from the original 707 pairs.}
\label{tab:transfer}
\small
\begin{tabular}{@{}lrrrrrrrr@{}}
\toprule
Dataset & Fixed & Filter & Bonus & Ratio & All & Points & Bonus gain & Ratio gain\\
\midrule
\transferdetail
\bottomrule
\end{tabular}
\end{table*}

\subsection{A different stereo acquisition setting}
After completing the original query test, we recorded a transfer protocol and applied the same procedure to two more collections.
We use all 24 default stereo pairs of the Middlebury mobile collection~\cite{mb21}, and the ten training scenes in the 2014 release~\cite{mb14} with perfect rectification and the default exposure.
The images were available to the broader project. This experiment tests transfer of a fixed rule without fitting or selecting a checkpoint on these pairs.
It is separate from training and evaluating the four larger networks.

Each example uses \texttt{im0.png} as the query and \texttt{im1.png} as the target.
We count matches within three pixels of the left-image projection using finite disparities with projected locations in the frame.
There is no separate occlusion mask in this test.
The floating-point values in \texttt{disp0.pfm} are disparities in pixels. We reverse the stored row order and use the sign of the header scale for byte order.
An initial reader multiplied these values by the header magnitude in error.
We corrected it and reran both collections.
All 170 combinations of pair and selection rule retained their feature and match hashes. The corrected evaluation changed their labels or inlier counts.
Throughout the supplement we report only the corrected values.

The 24 mobile pairs cover 11 physical scenes with one to three directions each.
We group by the scene name without the direction suffix.
We resample 11 scenes with replacement and divide the sum of pair differences by the number of pairs in the draw.
For the 2014 collection each scene supplies one pair.
We use the same number of draws and seed as in the main experiment.
The limited number of independent scenes makes the intervals approximate.

The primary stream averages 1.253 bpp on the 48 mobile views and 0.958 bpp on the 20 high-resolution 2014 views.
Lossless JPEG XL averages 2.480 and 2.139 bpp.
The archive is smaller on all 68 images, with maximum pixel error four.
The cap on the number of selected points stays fixed as the image dimensions grow.
The larger savings on these collections may therefore depend on resolution.
The five rules in Table~\ref{tab:transfer} reproduce both the selected features and the matched pairs on every image pair in these collections.

\subsection{What to do with a fixed descriptor budget}
For each target we compute HardNet features on the possible set $W$ once, in raster order.
The fixed and bounded rules use the scores specified in the main paper.
The filter control keeps only mutual nearest neighbors of the fixed lists whose target passes $d_1<0.8d_2$ against the query.
This step cannot introduce a point outside the fixed list.
The direct ranking control sorts $W$ by increasing $d_1/d_2$, using ratio one for a zero denominator.
It breaks ties by higher FAST response and then by lower raster index.
It takes the first point in each cell and retains the first 256 occupied cells at most.
Finally, the unrestricted list control passes the entire table $W$ to the matcher, in raster order.
It need not obey either cap.

All five programs see identical patch data on reconstructed and original rasters.
Only the bounded scoring rule calls for a guarantee on the result of a new additive bonus applied to the full proposal set.
For the other table uses, equality follows directly from the observation theorem after restricting the program to $W$.
In particular, direct ranking can use the descriptors of other possible sites, and it is unconstrained by the magnitude of the original FAST scores.
Applying this rule to every raw proposal would constitute a different experiment.

\subsection{Direct ranking on alternative files}
\begin{table*}[t]
\centering
\caption{Sorting the target table by descriptor distance ratio. The first three numerical columns give mean inliers per pair. HP precision is pooled over HPatches matches. The interval compares HPatches inliers with direct ranking on the uncompressed target. Exact counts the pairs out of 707 that reproduce the target feature list, scores, descriptors, matches and distances.}
\label{tab:tabctrl}
\small
\begin{tabular}{@{}lrrrrrr@{}}
\toprule
Target & KITTI & ETH3D & HPatches & HP precision (\%) & HP difference & Exact\\
\midrule
\tableuses
\bottomrule
\end{tabular}
\end{table*}

We added the comparison in Table~\ref{tab:tabctrl} after reviewing the ranking results in Table~\ref{tab:transfer}.
For every alternative file the decoder independently detects its possible sites at $D=8$, including when the encoder used $D=0$.
The query and final matcher remain fixed.
The last row ranks the source target using the next scene's query, switching back to the correct query for matching.

For HPatches the difference in inliers between capped JPEG XL and exact replay is $-0.19$ $[-0.35,-0.02]$.
For perspective, changing the ranking query to an unrelated view reduces the count by 25.92.
Direct ranking increases homography success over fixed selection by 1.21 percentage points $[-2.07,4.48]$. The evidence for an effect on this endpoint remains weak.

We also ignore scores, descriptors and order and ask which coordinate correspondences survive.
Among the 94,901 original links on 707 pairs, the fixed-point file retains 90,772, JPEG-LS retains 73,084 and capped JPEG XL retains 86,537.
They reproduce the complete coordinate set on 40, zero and 30 pairs, respectively.
Our archive retains all links.
The small difference in mean inliers therefore coexists with changes in the identity of many matches, even without floating-point comparison.

\subsection{Stability of registration decisions}
\begin{table}[t]
\centering
\caption{HPatches registration decisions for 580 pairs. Columns 1, 3 and 5 give the number of changed decisions at each pixel tolerance. Loss and Gain split the three-pixel changes by direction, relative to the original target.}
\label{tab:switch}
\small
\begin{tabular}{@{}llrrrrr@{}}
\toprule
Rule & Target & 1 & 3 & 5 & Loss & Gain\\
\midrule
\flipdetail
\bottomrule
\end{tabular}
\end{table}

We compared decisions in a post hoc analysis of the stored homography results, keeping the same matcher, inputs on the query side and RANSAC seed.
The threshold on four-corner mean error varies, while the estimator uses the same three-pixel threshold throughout.
A decision changes if the two mean errors fall on opposite sides of the evaluation threshold, with equality counted as a success.
Table~\ref{tab:switch} separates new failures from new successes.
For example, ranking by ratio with fixed-point files changes the total number of successes by just one at three pixels, yet changes the status of 51 individual pairs.
A change can correct an earlier failure. Agreement with source decisions measures repeatability, and a failure reproduced exactly still counts as a failure in the accuracy metric.

\section{Stress tests and reproducibility}
\subsection{Certifying a later guide score}
\begin{table}[t]
\centering
\caption{Increasing the scale of the XFeat guide bonus on one fixed archive. Counts are complete lists out of 950 views. The final column is the fraction of 237,523 points certified with their score and exact patch.}
\label{tab:cert}
\small
\begin{tabular}{@{}rrrrr@{}}
\toprule
Scale & Observed & Bins only & With absence & Points (\%)\\
\midrule
0   &950&167&950&100.00\\
4   &950&72 &950&100.00\\
8   &950&49 &950&100.00\\
12  &447&22 &277&99.22\\
16  &73 &6  &47 &97.11\\
24  &4  &0  &4  &92.06\\
32  &1  &0  &1  &86.66\\
64  &0  &0  &0  &66.94\\
255 &0  &0  &0  &37.71\\
\bottomrule
\end{tabular}
\end{table}

Table~\ref{tab:cert} uses the XFeat confidence and reliability map computed on the common guide.
The scale $D'$ replaces $D$ only in the later score, never in the file.
The observed result compares the original and decoded ordered coordinates, updated scores and selected raw patches.
The bins-only test already conditions on the exact protected pixels.
The stronger test additionally conditions on absence from the recovered possible set, using the original $D=8$.
On every accepted whole list, the program confirmed all entries from independent source evaluation.
Each certified subset was checked against both actual lists.
The scale-dependent results are descriptive of this guide score.
Different bonuses with the same maximum can give very different certificate coverage.

\paragraph{Prefix variant.}
Rank the exactly known proposals with updated keys.
For each remaining site compute a pessimistic key and compare it with the corresponding blocking threshold formed on the known list.
If all such sites are excluded, the list is certified.
Otherwise take the largest threatening key and keep the initial segment of known winners whose keys are strictly greater.
No outsider can reorder that segment because all keys that could enter have a smaller value.
The subset test in the paper can certify additional members below this prefix without certifying their absolute ranks.
The checked implementation verifies integer ranges before key arithmetic and rejects negative, oversized, or incorrectly shaped bonus arrays.

\subsection{A detector with no FAST gate}
To test a rule that can search every location, we train an additional shallow network after looking at the results of bounded rescoring.
It receives only a raw $5\times5$ neighborhood at inference.
The teacher is XFeat on the guide.
On each of the 200 development images, take 128 high responses and 384 uniformly sampled sites from the set with fully protected neighborhoods.
The two sets may overlap.
The training target is $s/(s+0.01)$ as in the guide experiment.
We center the 25 gray values, divide by 32, and fit eight filters with absolute activations and a linear logit by binary cross-entropy.
Training uses AdamW for 20 epochs with learning rate 0.006 and weight decay 0.003.

For evaluation we subtract the mean of each learned filter, scale the full filter tensor by its maximum absolute value to range 63, round to integers, and correct the central weight to make each sum zero.
Output coefficients undergo a separate scale and rounding to range 63.
The common bias is dropped for ranking.
This defines a separate integer scoring function $s(x)=\sum_j v_j |w_j^\top x|$.
The reference is this integer function on the raw source.
It is neither a quantization guarantee for the floating-point model nor an accuracy claim for the student.

For an interval box with endpoints $\ell,u$, put
\begin{align}
c_j&=|w_j^\top(\ell+u)|,\qquad
r_j=|w_j|^\top(u-\ell),\\
m_j&=\max(0,c_j-r_j)/2,\quad
M_j=(c_j+r_j)/2 .
\end{align}
These bound the absolute response.
For positive output weights use $M_j$ in the upper score and for negative weights use $m_j$.
Both signed endpoints before the absolute value are twice integers, so the divisions here are exact on these inputs.
We verified the upper score against both rasters at every valid site, and the convolution arithmetic by direct integer evaluation on selected patches.
Use the same grid and border as before, with no proposal threshold.
Apply the subset test to all locations, counting a selected point only if the required neighborhood is protected.

\begin{table}[t]
\centering
\caption{The raw detector outside the proposal rule. Common is observed membership overlap. The next two columns are guaranteed fractions with an exact score or full patch. Lists counts views with identical ordered positions and scores.}
\label{tab:raw}
\small
\begin{tabular}{@{}lrrrrr@{}}
\toprule
Set & $k$ & Common & Score & Patch & Lists\\
\midrule
KITTI & 64&99.57&94.72&56.67&122/200\\
ETH3D & 64&96.79&78.65&51.56&21/54\\
HPatches &64&98.40&77.40&39.51&207/696\\
\midrule
KITTI &256&97.54&80.40&41.40&0/200\\
ETH3D &256&90.17&57.88&36.24&1/54\\
HPatches &256&95.52&60.88&27.97&3/696\\
\bottomrule
\end{tabular}
\end{table}
Although most points remain members, only four of 950 lists agree in order and score at $k=256$ (Table~\ref{tab:raw}).
Even an exactly known $5\times5$ score does not imply that the surrounding $33\times33$ descriptor patch is known.

\subsection{Storage controls for stock XFeat}
\begin{table*}[t]
\centering
\caption{Native XFeat, using both images directly. Rates are mean bpp. Inliers are verified per pair. Retained is the percentage of all original matched coordinate tuples also matched on the reconstructed rasters, pooled within a dataset.}
\label{tab:native}
\small
\begin{tabular}{@{}lrrrrrrrrr@{}}
\toprule
&\multicolumn{3}{c}{KITTI}&\multicolumn{3}{c}{ETH3D}&\multicolumn{3}{c}{HPatches}\\
\cmidrule(lr){2-4}\cmidrule(lr){5-7}\cmidrule(l){8-10}
Input & bpp & Inliers & Retained & bpp & Inliers & Retained & bpp & Inliers & Retained\\
\midrule
Original (lossless XL) &3.335&17.52&100.0&2.931&46.44&100.0&3.575&45.65&100.0\\
Capped JPEG XL &2.398&17.40&82.9&2.273&46.04&79.0&2.331&45.51&75.3\\
Capped JPEG &2.300&17.16&75.8&2.174&46.41&72.7&2.222&44.91&67.9\\
JPEG-LS near 4 &1.326&16.09&55.4&1.093&39.48&42.7&1.377&40.68&40.2\\
Guide only &1.347&15.91&54.1&1.120&37.59&39.5&1.432&39.59&39.3\\
Primary archive &2.399&16.59&75.2&2.301&40.56&71.1&2.358&42.35&59.2\\
\bottomrule
\end{tabular}
\end{table*}

Table~\ref{tab:native} evaluates the unrestricted native detector rather than features sampled at selected positions.
Use the native single-scale XFeat settings, with a cap of 256 points and confidence threshold 0.05, followed by MNN.
We compare the identity of coordinates as well as the average number of correct matches.
The paired inlier changes for the archive relative to original images are $-0.93$ $[-1.40,-0.48]$, $-5.89$ $[-8.37,-3.67]$ and $-3.30$ $[-4.26,-2.45]$.
These declines are a limitation for clients that require native full-image features.

The budget for each capped stream is the exact primary byte count on that image.
If the effort-7 lossless JPEG XL stream fits, use it.
Otherwise run 12 bisections on $\log_2$ distance between $-7$ and 4 at effort 3 and retain a tested feasible stream.
For JPEG, search the integer quality range 1 through 100 with optimized entropy coding.
We require feasibility only. These searches need neither exact byte matching nor a monotonicity guarantee.
The peak absolute errors observed for capped JPEG XL were 8, 6 and 12 across the three collections.
JPEG-LS in near-lossless mode uses a bound of four grayscale levels without a byte search.
The same XFeat model and MNN implementation are used on all these files.
Ground truth never enters the choice of quality.

\subsection{Timings}
\begin{table}[t]
\centering
\caption{CPU median encode/decode times, milliseconds per native frame. Results include both bitstream construction and parsing in memory, measured separately.}
\label{tab:timing}
\small
\begin{tabular}{@{}lrrr@{}}
\toprule
Stream & KITTI & ETH3D & HPatches\\
\midrule
Iterative &60.5/42.7&23.1/18.0&72.6/54.4\\
Explicit &62.7/15.1&24.6/9.7&73.0/24.5\\
Lossless JLS &17.6/14.6&11.6/9.8&28.0/22.9\\
Lossless JXL &483.2/47.5&285.4/34.2&670.9/71.8\\
\bottomrule
\end{tabular}
\end{table}
We selected 12 evenly spaced held scenes per dataset by rounding linearly spaced indices in the ordered scene list.
We timed the first image of each scene on an AMD Ryzen 9 9955HX CPU.
After one warm-up round we ran three rounds in randomized order, took the median per image and then the median over images (Table~\ref{tab:timing}).
We used one process, one OpenCV thread, one JPEG XL thread, Python 3.13.5, NumPy 2.2.6, OpenCV 4.12.0, imagecodecs 2025.8.2 and pyjpegls 1.5.1.
Disk access, post-decode verification and feature extraction were excluded.
The archive uses a Python reference implementation calling native routines.
These measurements describe the specific implementations, settings and host.
The training and evaluation logs include periods of overlapping GPU work, so their durations are unsuitable as isolated latency comparisons.

\subsection{Numerical and replication checks}
The compact-model dense audit takes the first frame of every twentieth scene before splitting KITTI by scene index.
Each model therefore has ten KITTI, two ETH3D and six HPatches frames, each tested on two rasters.
The 36 executions include five KITTI development scenes.
For both compact models, scores and order were identical between the full and restricted scans.
Only the CNN showed a descriptor discrepancy when the input grouping changed.
The primary tests use a fixed order and batch policy.
We also changed the CPU thread count for HardNet from three to two on the first five Middlebury 2021 pairs in alphabetical order. Six of ten descriptor arrays changed, by at most $8.95\times10^{-8}$ per component. The source and reconstruction agreed exactly at each fixed thread count. The reported transfer results use three threads.

Other checks include exact byte counts, bounds on every decoded grayscale pixel, equality of guide and required pixels, and hashes of complete detector outputs where equality is expected.
The synthetic tests also check order ties, degenerate proposal sets and rejection of out-of-range bonus arithmetic.
The implementation assumes trusted files generated by the supplied writer.
A production archive should independently enforce bounds on dimensions, decompression and malformed inputs.

\section{Storage at higher densities and map reuse}
\label{sec:newtests}
We designed these follow-up experiments after observing the large support at higher caps. They reuse the evaluation images. The original training and matching comparisons use the frozen primary files at $k=256$. The additional encoding changes the representation of the repaired image, leaving its pixels unchanged.

\subsection{Two lossless planes}
We compute all repairs before writing either plane.
A 16-byte header carries a format identifier, $B,r$, cell width, $k,D,\tau$ and the length of the first payload. Both planes use single-threaded lossless JPEG XL at effort 7, as does the source image control. Decoding adds the raw plane to the lifted index plane. A zero in both planes needs no special treatment: either interpretation reconstructs zero. This is a lossless representation of a generally lossy reconstruction.

\begin{table}[t]
\centering\small\setlength{\tabcolsep}{4pt}
\caption{Higher point budgets. Mean selected count before bonuses, mean bpp for primary (P) and split (S), percentage saved by S over lossless JPEG XL with paired 95\% scene intervals, and number of larger S files. No fallback.}
\label{tab:dense}
\begin{tabular}{@{}lrrrrrr@{}}
\toprule
Set & $k$ & Picked & P & S & Saved (\%) & Larger\\
\midrule
KITTI & 256 & 254 & 2.40 & 2.07 & 38.1 [37.4,38.9] & 0\\
 & 512 & 506 & 3.05 & 2.54 & 23.8 [22.8,24.9] & 0\\
 & 1024 & 844 & 3.53 & 2.86 & 14.2 [12.7,15.9] & 0\\
 & 2048 & 871 & 3.54 & 2.87 & 14.1 [12.5,15.8] & 0\\
\midrule
ETH3D & 256 & 230 & 2.30 & 1.82 & 37.8 [33.7,42.2] & 0\\
 & 512 & 334 & 2.53 & 1.97 & 32.6 [26.6,38.8] & 0\\
 & 1024 & 400 & 2.60 & 2.02 & 31.2 [24.1,38.1] & 0\\
 & 2048 & 402 & 2.60 & 2.02 & 31.2 [24.1,38.1] & 0\\
\midrule
HP & 256 & 250 & 2.36 & 2.09 & 41.4 [39.2,43.7] & 0\\
 & 512 & 475 & 2.78 & 2.44 & 31.8 [29.3,34.4] & 1\\
 & 1024 & 821 & 3.15 & 2.72 & 23.9 [21.5,26.4] & 6\\
 & 2048 & 1223 & 3.37 & 2.88 & 19.4 [16.9,22.1] & 6\\
\bottomrule
\end{tabular}
\end{table}

Table~\ref{tab:dense} includes every profile header and stream. We checked the source digest, equality with the primary reconstruction at each cap, the guide, maximum error, possible set and required pixels in all 3,800 trials. The primary files at 256 also match the original frozen hashes. We use one minus the ratio of mean image rates, resampling scenes with replacement 10,000 times within each collection. Stereo mates and all six views in an HPatches sequence stay together. These descriptive intervals do not correct for exploratory design.

The cap need not bind. At 2,048 and cell width 16, no KITTI or ETH3D view fills the list. We therefore also test cells of width eight. This changes the selection rule and is evaluated against its own source observations.
\begin{table}[t]
\centering\small\setlength{\tabcolsep}{4pt}
\caption{Scene subsample. Average list length and bpp. One encodes the entire repaired raster as a single lossless JPEG XL image. Table sends $W$ and the two planes without repairs. S sends the two repaired planes.}
\label{tab:splitcontrol}
\begin{tabular}{@{}lrrrrrrr@{}}
\toprule
Set & $k$ & Cell & Picked & Source & One & Table & S\\
\midrule
KITTI & 256 & 16 & 256 & 3.46 & 2.40 & 2.13 & 2.12\\
 & 2048 & 16 & 900 & 3.46 & 3.09 & 3.05 & 3.00\\
 & 2048 & 8 & 1932 & 3.46 & 3.08 & 3.08 & 2.99\\
\midrule
ETH3D & 256 & 16 & 210 & 2.73 & 1.73 & 1.58 & 1.56\\
 & 2048 & 16 & 364 & 2.73 & 1.89 & 1.80 & 1.78\\
 & 2048 & 8 & 794 & 2.73 & 1.90 & 1.84 & 1.79\\
\midrule
HP & 256 & 16 & 256 & 3.62 & 2.49 & 2.20 & 2.19\\
 & 2048 & 16 & 1134 & 3.62 & 3.03 & 2.94 & 2.90\\
 & 2048 & 8 & 1701 & 3.62 & 2.97 & 2.89 & 2.83\\
\bottomrule
\end{tabular}
\end{table}

We take the first view of every fifth scene starting at the first in file order (20 KITTI, six ETH3D, 24 HPatches).
Table~\ref{tab:splitcontrol} separates plane splitting from simply switching to JPEG XL. One receives the profile for free. Table uses the same header and codecs as S plus the primary compressed site list. We verify the guide, list and raw patch union for Table. At width eight, 28 of 50 views select all 2,048 points. Split beats lossless source storage on all 28.

There is no universal strict saving. As the protected union approaches the frame, the split representation can approach or exceed the source size. With a shared external profile one can also encode the source losslessly and keep the shorter file. Native JPEG XL and our split header have distinct signatures. This optional escape retains the required observations but can change pixels outside the support and incurs another encode.
The 13 regressions in 3,800 trials all occurred on HPatches. We re-encoded each with this option and verified the original lossless file hash and image.

\begin{table}[t]
\centering\small\setlength{\tabcolsep}{4pt}
\caption{Storage-only CPU times (ms). No matching, file I/O, hashes or post-decode checks. Table here is the two-plane table from Table~\ref{tab:splitcontrol}.}
\label{tab:densecost}
\begin{tabular}{@{}lrrrr@{}}
\toprule
 & \multicolumn{2}{c}{$k=256$} & \multicolumn{2}{c}{$k=2048$}\\
Method & Encode & Decode & Encode & Decode\\
\midrule
Primary & 71.8 & 42.1 & 59.3 & 43.8\\
One & 605.5 & 62.1 & 664.1 & 71.2\\
Table & 881.2 & 111.7 & 950.6 & 102.2\\
Split & 971.1 & 109.4 & 985.2 & 107.5\\
Lossless source & 611.4 & 64.1 & 610.6 & 63.2\\
\bottomrule
\end{tabular}
\end{table}

Table~\ref{tab:densecost} uses the first, rounded midpoint and last scene of each subsample, nine views in total, at cell width 16. We randomize method order in one warm-up and three measured rounds, take medians per view and then across views. Both timing studies here shared a Ryzen 9 9955HX with concurrent jobs. They describe implementation costs under load. Split pays for two entropy codes and is most relevant to offline storage.

\subsection{Reading the table or detecting again}
We fix each original first-view query and use the 707 other views as targets (100, 27 and 580 respectively).
Table~\ref{tab:direct} tests direct ratio ranking with HardNet and mutual nearest neighbors. The same primary patch-only bytes supply both a direct client that reads $W$ and a raster client that recomputes it. This comparison isolates the interface. The repaired client also recomputes $W$. Exact output includes ordered target coordinates, scores, descriptor bytes, matched indices, coordinates and distances. Only the direct client bypasses detection.
\begin{table}[t]
\centering\small\setlength{\tabcolsep}{4pt}
\caption{Primary-profile target files. Changed three-pixel homography decisions (Flip) use 580 HPatches pairs. CPU times in ms include a fresh JPEG XL budget search for the capped encoding. Online includes decoding and matching.}
\label{tab:direct}
\begin{tabular}{@{}lrrrrrr@{}}
\toprule
Client & bpp & Exact & Flip & Enc. & Dec. & Online\\
\midrule
Direct & 2.3412 & 707 & 0 & 27.3 & 13.8 & 333.9\\
Unrepaired & 2.3412 & 134 & 38 & 22.6 & 12.7 & 358.8\\
Repaired & 2.3419 & 707 & 0 & 48.1 & 32.2 & 385.9\\
Lossless XL & 3.4844 & 707 & 0 & 530.4 & 52.7 & 398.1\\
Capped XL & 2.3185 & 28 & 54 & 1166.4 & 23.1 & 394.8\\
\bottomrule
\end{tabular}
\end{table}
The unrepaired raster changes the possible set for 630 targets. Of these, 57 still give exactly the same result. On HPatches it yields 89.94 inliers per pair versus 89.36 on the source, despite changing 38 decisions.
Repair adds 49,072 bytes over all targets. Direct access gives the same guarantee to clients that accept a site list, without this overhead.
Timing uses target view one (zero-based) in six evenly spaced scenes per collection, three CPU threads for HardNet, cached queries and the median protocol above. The online median is computed from per-run sums.

\subsection{From a gallery to a camera pose}
Each left image defines a map with supplied depth. We recover depth from focal length, calibrated baseline and positive disparity, including occluded samples where available. Calibration and depth are shared inputs outside all image budgets. Stereo ground truth contributes to map construction, so this tests calibrated map reuse rather than independent scene reconstruction.

A right image queries its own collection with no reference ID supplied to the search. We average HardNet descriptors at unbonused sites, normalize the mean and retrieve five maps by cosine similarity. For each map we rank possible sites by the distance ratio to the query, match mutually and lift matched map points with valid depth to 3D. AP3P RANSAC uses a three-pixel threshold, 2,000 iterations, confidence 0.995 and seed 43173. We refine on inliers by Levenberg--Marquardt and require six inliers and six points in front of the camera. The largest accepted inlier count wins, with retrieval order breaking ties. If no pose is accepted we abstain.

\begin{table}[t]
\centering\small\setlength{\tabcolsep}{4pt}
\caption{Closed-set stereo retrieval and localization. Counts over 127 queries. Hit denotes correct map among five, ID the selected correct map. Same requires the source map ID and identical pose bytes or a repeated abstention. Last three columns require correct ID and pose within 5 cm/$0.5^\circ$, 10 cm/$1^\circ$ and 25 cm/$2^\circ$.}
\label{tab:pnp}
\begin{tabular}{@{}lrrrrrr@{}}
\toprule
Map & Hit & ID & Same & 5 & 10 & 25\\
\midrule
Source & 127 & 125 & 127 & 111 & 123 & 125\\
Primary & 127 & 125 & 127 & 111 & 123 & 125\\
XL at primary & 127 & 125 & 4 & 110 & 122 & 125\\
Split & 127 & 125 & 127 & 111 & 123 & 125\\
XL at split & 127 & 125 & 3 & 115 & 120 & 124\\
\bottomrule
\end{tabular}
\end{table}

For Table~\ref{tab:pnp} we refit the JPEG XL control independently to each map's primary or split ceiling with the original search. Mean map rates are 2.436 and 2.092 bpp, respectively. Both archives reproduce the five candidate records, including failed estimates. At the split ceiling, JPEG XL changes three successes into failures at 10 cm/$1^\circ$. At the tighter threshold it gains seven and loses three. The ranking by total successes therefore depends on tolerance. Exact ID is strict for ETH3D, where some images show almost the same location. Each query has a designated mate. The experiment does not address open-set rejection or temporally separated revisits.

With the true map supplied, the source and both archives yield 126 poses and one failure. They pass the 10 cm/$1^\circ$ test 124 times. JPEG XL at the primary ceiling passes 123 times, losing two successes and gaining one. Median center error is smaller for this control (1.58 vs.\ 1.84 cm). Yet 50 of the 126 jointly solved pairs shift by over 1 cm relative to the original estimate, including eight over 5 cm. At 5 cm/$0.5^\circ$ both obtain 111 successes but six change in each direction. Repeatability and accuracy answer different questions.

\section{Learned detectors and multiscale evidence}
\label{sec:p1}
These extensions use new files with fixed access rules. They do not retroactively expand the guarantee of the original FAST archive. All three new raster profiles use the same error bound $B=4$. Learned weights are shared, as in the primary experiments. File sizes include all headers, placement data where needed, and both JPEG XL payloads. All rates below exclude fallback and use effort 7.

\subsection{Dense detector with an adjustable readout}
The detector from Sec.~D.2 now defines the encoding profile. It scans every location at least 16 pixels from each border, without a FAST gate or response threshold. Its eight learned integer filters $w_c$ produce $z_{ic}=|w_c^\top p_i|$ on a raw $5\times5$ patch. The nominal output weights are $(16,27,9,22,56,40,6,-63)$. These integer scores use the scalar keys $ns_i-i$ for $n$ level pixels, which represent the score-first order $\kappa$ with smaller index breaking ties. The interval proof uses the lexicographic endpoint keys defined in the main paper; it does not assume these integer spacing properties. We take one point per $16\times16$ cell, then the top 192, 48 and 16 at factors $f=1,2,4$ respectively. Quotas are independent and unused slots are not transferred.

For each level, discard incomplete blocks at the bottom and right of the original. For each disjoint $f\times f$ block with sum $S$, the output is $\lfloor(S+\lfloor f^2/2\rfloor)/f^2\rfloor$. Factor four operates directly on the original. Level coordinate $u$ maps to $fu+(f-1)/2$ along each axis. This convention fixes the sample locations for the three-pixel projection test. Disparity lookup uses the nearest integer; the displacement acts on the mapped coordinate.

\paragraph{Numerical semantics.}
All grey levels are integers in $\{0,\ldots,255\}$. The eight filters have integer entries and, at each valid center, each map $z_{ic}=|w_c^\top p_i|$ and nominal score $a_i=v_0^\top z_i$ are exact integers; the stored scores were checked against an independent integer evaluation of the same sums. The admissible readouts are the integer vectors $v=v_0+\Delta$ with $\Delta\in\mathbb Z^8$ and $\|\Delta\|_1\le\rho$ (265,729 vectors at $\rho=8$). For every site the endpoints $l_i=a_i-\rho\max_c z_{ic}$ and $u_i=a_i+\rho\max_c z_{ic}$ are integers, and both endpoint keys are compared as integer pairs, equivalently as scalar keys $sn-i$ for an $n$-pixel level. No floating-point rounding enters endpoint construction or the ordering test. The interval formulation in the main paper also holds for real $v$ in the same $\ell_1$ ball, but the enumeration and codec verification cover only the integer family. A later readout evaluated in floating point is covered when its computed scores remain inside $[l_i,u_i]$ before ranking; its own rounding error must be absorbed into $\rho$ or otherwise verified.

The resampler uses only integer sums: at factor $f\in\{2,4\}$ each complete $f\times f$ source block with sum $S$ maps to $\lfloor(S+\lfloor f^2/2\rfloor)/f^2\rfloor$, with the rounded-down pixel centred at level coordinate $(u,v)\mapsto (fu+(f-1)/2,\,fv+(f-1)/2)$. A radius-16 level patch therefore consists of all $f\times f$ source blocks of its $33\times33$ level sites; the encoder protects their union and repairs at the same level granularity. Right and bottom blocks that are not complete are discarded before any level is scored. These integer conventions fix every tie and every input to the filters.

\paragraph{Why a shared repair loop is needed.}
Protect the union of the source blocks for the $33\times33$ patches at all outer-set sites. For each additional site in a reconstructed level, restore only the blocks used by its $5\times5$ score calculation. Any repair can change another level, so every round tests all levels again. The decoder adds the two decoded planes, with no need to infer a repair history. A 47-byte header identifies the profile, radius in weight space, quotas, weight digest and payload boundary. The source footprint is sufficient; other changes to pixels within a block can preserve its rounded mean.

\begin{table}[t]
\centering\small\setlength{\tabcolsep}{3.5pt}
\caption{Three levels with $\rho=8$, all 950 views. Mean file rates, savings over lossless JPEG XL with 95\% paired scene intervals, mean fraction of source pixels restored and mean selected sites replaced by the new linear readout.}
\label{tab:p1rates}
\begin{tabular}{@{}lrrrrr@{}}
\toprule
Set & bpp & XL & Saved (\%) & Area (\%) & Moved\\
\midrule
KITTI & 2.49 & 3.34 & 25.4 [24.5,26.2] & 55.0 & 15.19\\
ETH3D & 2.22 & 2.93 & 24.2 [21.0,27.5] & 60.3 & 25.89\\
HPatches & 2.56 & 3.57 & 28.4 [26.1,30.7] & 50.5 & 15.08\\
\bottomrule
\end{tabular}
\end{table}
We verified the guide, full outer set at each scale, required patch pixels and peak error on every frame. Table~\ref{tab:p1rates} uses the paired scene procedure from Sec.~E. Across the 950 views no file exceeded its lossless control. We repaired 671 views in at most 8 rounds. Without repair the nominal ordered indices and scores differed on 29 views. Counting changed rankings alone understates the need to protect other readouts.

\paragraph{Linear update.}
On KITTI development scenes 0--99, we sample 256 valid sites per view and level, 153,600 in total. We fit a new readout to the square root of the Shi--Tomasi minimum eigenvalue (block width five, derivative width three). Centering removes an intercept and scaling matches the nominal response standard deviation. We minimize squared error over all 265,729 integer vectors within $\ell_1$ distance eight. Only the final weight changes, from $-63$ to $-55$. This head was fitted independently of encoding. The encoder never sees the refitted weights. The interval set may contain sites that no shared weight vector can select.

Against a separate 64-bit dense computation, the new head replaces 14,929 of 243,200 selected sites across 950 views. We compare level, index, score and exact patch union to the decoded output. Every comparison agrees.

\paragraph{An unseen nonlinear correction.}
After the 950 files were generated and hashed, we trained a new $5\times5$ convolution with eight filters, ReLU and a scalar output on 76,800 development patches. Its regression label is $8\lambda_1\lambda_2/((\lambda_1+\lambda_2)^2+10^{-12})-1$ using nonnegative structure tensor eigenvalues. We subtract the center intensity and use Adam for 12 epochs. Quantization gives an integer prediction $g_i$ at scale 32,768. We add
\[
 \left\lfloor 8\|z_i\|_\infty\,
 \frac{\operatorname{clip}(g_i,-32768,32768)}{32768}\right\rfloor
\]
to the nominal detector score. This lies inside the archived interval even at negative endpoints. The new filter weights are independent of the original ones. The original responses and local bound are still required. This correction replaces 20,893 selections on 950 images. All 950 outputs agree in order, score and patch content. We test correspondence quality separately for the two linear readouts.

\begin{table}[t]
\centering\small\setlength{\tabcolsep}{4pt}
\caption{First view of every fifth test scene, 50 images. Files at a common 256-point cap. Replay checks the refitted head at the displayed scales, including scores and patches.}
\label{tab:p1trade}
\begin{tabular}{@{}lrrrr@{}}
\toprule
Profile & bpp & Saved (\%) & Area (\%) & Replay\\
\midrule
Native, $\rho=8$ & 2.140 & 38.0 & 34.2 & 50\\
Three, $\rho=0$ & 2.252 & 34.7 & 42.4 & 1\\
Three, $\rho=8$ & 2.491 & 27.8 & 52.5 & 50\\
Three, $\rho=16$ & 2.701 & 21.7 & 61.6 & 50\\
Joint raster & 2.733 & 20.8 & 62.6 & 50\\
\bottomrule
\end{tabular}
\end{table}
\paragraph{One image for three clients.}
The joint variant of Table~\ref{tab:p1trade} starts with the union of the FAST support at $D=8$, the three-level CNN support at $\rho=8$, and the guide XFeat crop support below. Each round rechecks both FAST and CNN outer sets. XFeat reads only the common guide for detection. Restoring additional pixels cannot change that guide. The same finite progress argument applies to the union. We verify the FAST observations, CNN sets and both linear readouts, and the guide detections and all their crop reads on the same decoded raster. The file includes an extra 36-byte profile tag and digest. This is a support audit on 50 views, separate from the matching runs.

\subsection{What does a scale change do to matching?}
We take all views of the same systematic subsample: 20 KITTI scenes, six ETH3D scenes and 24 HPatches sequences. These yield 196 views and 146 pairs. HardNet takes offsets $-16$ through 15, using identical batching on both sides. We concatenate features in scale order and match by mutual nearest neighbors across all levels. For each of the two linear heads, all scores, positions, descriptors, indices and match distances agree between the source and the corresponding three-level raster. The single-scale comparison reallocates all 256 slots to the native level. For the refitted detector this three-level allocation changes the inlier count by $-0.45$ $[-2.45,1.60]$ on KITTI, $+5.50$ $[1.33,9.83]$ on ETH3D and $+1.43$ $[-1.33,4.03]$ on HPatches (paired scene bootstrap). On the original FAST files the refitted program reproduces no complete pair in this test. This is a change of access profile, not a byte-matched comparison.
\begin{table}[t]
\centering\small\setlength{\tabcolsep}{4pt}
\caption{Mean three-pixel inliers on the same pairs. Every row uses HardNet. Raw XFeat and guide XFeat differ in the input to the detector. The raw XFeat row uses an explicit table for replay.}
\label{tab:p1quality}
\begin{tabular}{@{}lrrr@{}}
\toprule
Detector and scales & KITTI & ETH3D & HPatches\\
\midrule
CNN refit, native & 25.75 & 41.17 & 71.93\\
CNN nominal, three & 25.70 & 45.67 & 73.99\\
CNN refit, three & 25.30 & 46.67 & 73.36\\
Guide XFeat, native & 15.30 & 32.00 & 36.62\\
Guide XFeat, two & 14.35 & 33.33 & 39.17\\
Raw XFeat, two & 14.15 & 39.67 & 43.88\\
\bottomrule
\end{tabular}
\end{table}
\paragraph{Two XFeat interfaces.}
In the guide profile we run the pretrained detector on $G(x)$ and its half-resolution box image. We round sparse positions to nearest pixels, reject incomplete crops, and keep the first 192 and 64 valid sites respectively from up to 4,096 outputs per scale. We repeat detection on the guide recovered from the decoded image. HardNet reads the corresponding raw crops in both runs.

In the raw profile we detect on the original pyramid and transmit ordered integer coordinates and float32 scores (eight bytes per site plus eight bytes for the table header). This freezes the detected locations while permitting new patch descriptors. Both variants include the full two-plane stream, including its 13-byte header. Neither promises unchanged stock XFeat detection and description on arbitrary reconstructed inputs.
\begin{table}[t]
\centering\small
\caption{Two-scale XFeat profiles. Mean bpp for the raw-image lossless control, the guide detector and the table of raw detections. Percentages are savings over lossless.}
\label{tab:p1xfeat}
\begin{tabular}{@{}lrrrrr@{}}
\toprule
Set & XL & Guide & Saved & Table & Saved\\
\midrule
KITTI & 3.31 & 2.07 & 37.5\% & 2.11 & 36.5\%\\
ETH3D & 2.70 & 1.73 & 36.0\% & 1.73 & 35.9\%\\
HPatches & 3.54 & 2.09 & 40.9\% & 2.12 & 40.1\%\\
\bottomrule
\end{tabular}
\end{table}
Tables~\ref{tab:p1quality} and~\ref{tab:p1xfeat} concern different storage and feature interfaces. Rates exclude shared weights. Inlier counts depend on both scene and point allocation. The small ETH3D subset in particular does not support population-level accuracy claims.

\paragraph{A failing footprint.}
Keeping a $32\times32$ native crop at each back-projected center instead of the full $64\times64$ footprint changes 12,377 of 12,544 half-scale descriptors. None of 146 matching results remains identical. Yet mean inliers shift only from 35.53 to 35.51. The full footprint restores all 146. A change of resampling kernel, geometric alignment or detection input generally requires recomputing the support.

\begin{table*}[t]
\centering
\caption{Full 950-view comparison of PYR1 and same-contract guide-plus-residual baselines. Mean bpp is computed per view and then averaged. Saving is relative to the baseline mean bpp. Wins count views where the baseline is strictly smaller than PYR1; the remaining views are PYR1 wins.}
\label{tab:samecontract}
\small
\begin{tabular}{@{}lrrrr@{}}
\toprule
Method & Mean bpp & Total bytes & Saving of PYR1 & Baseline wins \\
\midrule
PYR1 primary & \textbf{2.524992} & \textbf{216,555,856} & -- & -- \\
Guide+residual, JXL/JXL & 2.768584 & 234,740,518 & 8.80\% & 4/950 \\
Guide+residual, JLS/JLS & 3.228172 & 275,278,991 & 21.79\% & 0/950 \\
Guide+residual, JXL/JLS & 3.042447 & 257,170,293 & 17.01\% & 0/950 \\
Guide+residual, JLS/JXL & 2.954308 & 252,849,216 & 14.53\% & 0/950 \\
\bottomrule
\end{tabular}
\end{table*}

\begin{table}[t]
\centering
\caption{Best same-contract baseline (guide+residual, JXL/JXL) by dataset. The four baseline-winning views are all HPatches.}
\label{tab:samecontract_sets}
\small
\begin{tabular}{@{}lrrr@{}}
\toprule
Set & Views & PYR1 bpp & Baseline bpp \\
\midrule
KITTI & 200 & 2.488586 & 2.751285 \\
ETH3D & 54 & 2.221144 & 2.619586 \\
HPatches & 696 & 2.559028 & 2.785115 \\
\bottomrule
\end{tabular}
\end{table}

\section{Same-contract coding baseline}
\label{sec:samecontract}

To separate the selection rule from the particular two-plane container, we recode the same guide, protected set and reconstruction with a full guide plus sparse protected residuals. Let $M$ be the protected pixel set determined by the primary profile, $q$ the coarse guide, $G=\operatorname{lift}(q)$ and $B=4$. The baseline stores $q$ everywhere and stores on $M$ the residual
\begin{equation}
r_p=x_p-G_p+B+1,\qquad p\in M,
\end{equation}
with $r_p=0$ outside $M$. Thus $r_p\in\{1,\ldots,9\}$ on protected pixels and zero elsewhere. At decode time $M=(r>0)$ and $x_p=G_p+r_p-B-1$ on $M$, so the reconstructed raster, guide and protection mask agree exactly with PYR1. Both residual and guide streams use single-threaded lossless JPEG XL at effort 7, the same codec setting as PYR1, and the 47-byte header, profile parameters and detector signature are unchanged. No coordinates, indexes or side information are excluded from the baseline byte count.

We test both JPEG XL and JPEG-LS for each of the two streams. Guide/JPEG XL with residual/JPEG XL is the strongest fixed combination. All four variants decode to the same raster as PYR1 on every view in our 950-view evaluation; each source hash, PYR1 packet hash and reconstructed raster was checked.

\paragraph{Exceptions and mechanism.}
PYR1 is smaller on 946 of 950 views. The four exceptions are HPatches \texttt{v\_wapping} frames 0, 1, 2 and 4, a high-detail viewpoint-change sequence with dense line and dot texture. They have current rates 4.14--4.76 bpp and protected fractions 50.9--62.8\%; the other two frames of the same sequence have lower rates and PYR1 wins. The baseline replaces PYR1's protected raw plane by residuals relative to the guide, which saves 219,430--272,892 bytes on those views, but it must also store the full guide rather than only the guide outside the mask, which costs 215,166--259,660 bytes. The net baseline advantage is only 2,521--13,232 bytes (0.39--1.78\%). These are modest boundary cases rather than a different regime of image sizes or file headers. Across the whole set, PYR1 uses 8.80\% fewer mean bpp and 7.75\% fewer total bytes than the strongest baseline.

\paragraph{Scope.}
This baseline changes the representation of exactly the same observations; it is not a lower bound against all possible same-contract coding. It supports the claim that PYR1's rate advantage over the declared controls is not explained solely by its two-plane container. The four exceptions mean the advantage should not be stated as per-view dominance. The baseline is evaluated on the held 950-view test set described in the main paper's experiments, with the JXL/JXL setting fixed as the main same-contract control and the other three guide/residual codec pairs reported as sensitivity checks. It is a held-view test-set comparison under the paper's existing protocol, not a separate newly collected cohort or a re-split replication. The shared-readout diagnostic is a separate 12-view exploratory sample.
\subsection{Primary FAST against same-reconstruction baselines}
\label{sec:fastbaseline}
The PYR1 result above does not imply a coding advantage for the primary FAST container. We recode the 950 frozen primary sync files with two representations that decode to the same raster $y$ as the primary stream. Let $q$ be the stored guide index, $G=\operatorname{lift}(q)$ and $D=\{p:y_p\ne G_p\}$. The changed set covers 26.5\% of pixels on average. A guide-plus-sparse-residual stream stores $q$ everywhere and
\begin{equation}
r_p=y_p-G_p+B+1\quad(p\in D),\qquad r_p=0\quad(p\notin D).
\end{equation}
Both guide and residual planes are coded with single-threaded lossless JPEG XL at effort 7 under a 47-byte header. Decoding sets $y_p=G_p+r_p-B-1$ for $r_p>0$ and $y_p=G_p$ otherwise. A masked two-plane variant stores $y_p$ in a raw plane and $q_p$ in a coarse plane on complementary parts of $D$, and decodes their sum after lifting. Every tested packet was decoded and checked to equal the primary raster on all 950 views. No coordinates, masks or detector outputs are sent outside the counted planes.

\begin{table*}[t]
\centering\footnotesize
\caption{Primary FAST and two same-reconstruction baselines on the held 950 views. All rates are mean complete-file bpp averaged per view. Reduction is the percentage by which the guide+residual baseline lowers the primary mean bpp. Total bytes include the 47-byte baseline headers and the original primary headers. The last column counts views where the baseline file is strictly smaller than the primary.}
\label{tab:fastbaseline}
\begin{tabular}{@{}lrrrrrrrr@{}}
\toprule
Set & Views & Primary bpp & Guide+res.\ bpp & Reduction & Masked bpp & Primary bytes & Guide+res.\ bytes & Baseline smaller\\
\midrule
KITTI & 200 & 2.399261 & 2.167509 & 9.66\% & 2.780925 & 27,913,367 & 25,217,132 & 200/200\\
ETH3D & 54 & 2.301352 & 2.022426 & 12.12\% & 2.706393 & 5,604,545 & 4,908,915 & 54/54\\
HPatches & 696 & 2.358409 & 2.186605 & 7.28\% & 2.749994 & 166,099,889 & 152,012,047 & 690/696\\
\midrule
All & 950 & 2.363766 & 2.173252 & 8.06\% & 2.754028 & 199,617,801 & 182,138,094 & 944/950\\
\bottomrule
\end{tabular}
\end{table*}

The guide-plus-sparse-residual baseline is smaller than the primary stream on 944 of 950 views. It reduces mean bpp by 8.06\% and total bytes by 8.76\% (17,479,707 bytes). The six primary wins are all HPatches frames: \texttt{i\_fenis} frame 2, \texttt{i\_fog} frames 0, 1 and 3, and \texttt{i\_village} frames 0 and 3, where the primary file is smaller by 80--761 bytes. The masked two-plane baseline is larger than the primary on average (2.754 bpp) and smaller on only 50 views. Thus the primary stream's 21.5--34.0\% saving over lossless JPEG XL, reported in the main paper, must not be read as an advantage over stronger same-contract coding; its base-nine residual words and guide stream leave coding efficiency on the table. In contrast, PYR1 is smaller than its analogous JXL/JXL baseline on 946 of 950 views and its 8.80\% advantage is specific to that profile. Both comparisons are on the same held 950 views and existing protocol, not independent new cohorts. The present test only compares the declared residual and masked-plane constructions at JPEG XL effort 7; it is not a lower bound against all coders or an end-to-end timing study.

\subsection{Direct raster coding and sparse-residual controls}
\label{sec:directraster}
We add two controls requested by a reviewer. First, encode the final repaired raster $y$ directly as a native lossless JPEG XL stream at effort 7, with no separate guide, mask or profile header. A raster-only client decodes $y$ and reruns its detector; it needs neither a stored guide nor a stored feature table. For primary FAST this direct raster control averages 2.383466 bpp over the 950 held views, 0.83\% above the 2.363766 bpp primary stream and 3.63\% more total bytes (206,862,551 versus 199,617,801). It is smaller on 479 views: 52 of 54 ETH3D, 140 of 200 KITTI and 287 of 696 HPatches; by dataset its mean bpp is 13.26\% lower on ETH3D and 2.85\% lower on KITTI but 2.98\% higher on HPatches. It is therefore not a global improvement over primary FAST, and remains above the guide-plus-sparse-residual baseline (2.173252 bpp) that recovers the same rasters.

For PYR1 the direct raster control is clearly larger: 2.756048 bpp versus 2.524992, 9.15\% higher mean bpp and 10.97\% more total bytes (240,321,574 versus 216,555,856); it wins on only one of 950 views. Second, we test a PYR1 guide-plus-sparse-residual baseline that stores residuals only where $y\ne\operatorname{lift}(q)$, rather than on all protected-mask pixels. It averages 2.773175 bpp (9.83\% above PYR1; 8.65\% more total bytes) and wins on only three views. Restricting the residual to the changed pixels is also slightly larger than the earlier mask-residual baseline (2.768584 bpp). Thus neither direct raster coding nor this sparse residual control dominates PYR1's two-plane representation. For primary FAST, the guide-plus-sparse-residual recoding is the smallest of the tested encodings; the original primary stream, its direct raster control and its masked two-plane variant all average more. All variants were decoded and checked equal to the original decoded raster on every view. These are additional same-cohort controls on the held 950 views at JPEG XL effort 7, not new-cohort replications or lower bounds against all codecs.

\begin{table*}[t]
\centering\footnotesize
\caption{Direct-raster and sparse-residual controls on the held 950 views. FAST columns are mean bpp. PYR1 direct encodes the final raster alone; PYR1 sparse stores a full guide and residuals only where $y\ne\operatorname{lift}(q)$. All values are complete-file rates: native JXL for direct raster, 47-byte header plus two JXL streams for sparse.}
\label{tab:directraster}
\begin{tabular}{@{}lrrrrrrr@{}}
\toprule
Set & Views & FAST & FAST direct $y$ & PYR1 & PYR1 direct $y$ & PYR1 sparse\\
\midrule
KITTI & 200 & 2.399261 & 2.330884 & 2.488586 & 2.693688 & 2.752372\\
ETH3D & 54 & 2.301352 & 1.996283 & 2.221144 & 2.372592 & 2.625193\\
HPatches & 696 & 2.358409 & 2.428616 & 2.559028 & 2.803719 & 2.790634\\
\midrule
All & 950 & 2.363766 & 2.383466 & 2.524992 & 2.756048 & 2.773175\\
\bottomrule
\end{tabular}
\end{table*}

\subsection{How loose is the pointwise envelope under shared readouts?}
\label{sec:loose}
The pointwise outer set allows each site to attain its own favorable endpoint independently. For the dense detector the admissible readouts are the 265,729 integer weight vectors $v_0+\Delta$ with $\|\Delta\|_1\le 8$. We evaluate the full three-scale operating point on 100 stratified held views: 21 KITTI, 6 ETH3D and 73 HPatches, including the earlier 12 views and 88 views not used in that diagnostic. The quotas are $192,48,16$ at native, half and quarter resolution and $\rho=8$. At each level we enumerate all shared readouts. Every selected site must belong to the pointwise outer set, so we use that set as a candidate superset for the exact enumeration; this is exact, not an approximation. The original quarter-level counts were also checked against unrestricted brute-force enumeration. Enumerating all 300 view--level pairs took 159.6 s on eight worker processes.

\begin{table*}[t]
\centering\small
\caption{Three-scale shared-readout audit on 100 stratified held views. Sites are per-view means. Outer coverage and exact coverage are native-pixel fractions protected by radius-16 patches around the respective site sets. Reduction is relative to outer coverage.}
\label{tab:threelevelaudit}
\begin{tabular}{@{}lrrrrrrr@{}}
\toprule
Level & $k$ & Outer sites & Reachable sites & Reachable fraction & Outer coverage & Exact coverage & Coverage reduction\\
\midrule
Native & 192 & 757.76 & 224.54 & 33.6\% & 26.24\% & 19.31\% & 26.4\%\\
Half & 48 & 174.87 & 55.88 & 37.0\% & 30.49\% & 22.00\% & 27.9\%\\
Quarter & 16 & 54.82 & 18.65 & 40.8\% & 40.47\% & 30.28\% & 25.2\%\\
\bottomrule
\end{tabular}
\end{table*}

Table~\ref{tab:threelevelaudit} reports the result. The gap persists at every level: native resolution has 757.76 outer sites versus 224.54 reachable, so 533.22 sites (70.4\% of the outer count) are unreachable under the declared family. Mean per-view reachable fractions are 33.6\%, 37.0\% and 40.8\% for native, half and quarter. Radius-16 protection covers 26.24\%, 30.49\% and 40.47\% of native pixels for the outer sets, versus 19.31\%, 22.00\% and 30.28\% for the reachable unions. The reductions in coverage are 26.4\%, 27.9\% and 25.2\%, smaller than reductions in site count because candidate patches overlap. Thus the conservatism is not a small-scale artifact, and the original 12-view numbers are reproduced by the corresponding subset of this larger sample.

We also rebuilt the complete three-scale PYR1 files with the reachable support on all 100 views. At each level let $U_f$ be the source union of winners over all weights. The initial protection is the union of radius-16 source patches around all three $U_f$, mapped to native pixels. After decoding, for each level the encoder enumerates all weights on the current reconstructed level to obtain its winner union $D_f$. If $D_f$ contains positions outside $U_f$, it restores the radius-2 read support, in original pixels, of those extra competitors and repeats all levels until $D_f=U_f$ for every $f$. At termination the protected activations equal their source values at every member of every $U_f$, and there is no reachable winner outside $U_f$. Consequently every admissible shared readout selects the same ordered sites with the same scores on all three levels. The final two-plane file uses the standard PYR1 header, quotas and lossless JPEG XL effort 7; every decoded raster was checked equal to the encoded reconstruction with peak error at most four. The standard control is the full three-scale pointwise-outer PYR1 with its ordinary repairs; the regenerated outer files match the frozen PYR1 archive hashes.

\begin{table*}[t]
\centering\small
\caption{Complete three-scale PYR1: pointwise-outer standard archives versus exact-support archives on the same 100 views. Mask coverage is the union of native pixels protected at all levels. Mean paired saving averages per-view byte reduction; total-byte reduction is computed from summed bytes.}
\label{tab:threelevelarchive}
\begin{tabular}{@{}lrrrrrrr@{}}
\toprule
Set & Views & Outer bpp & Exact bpp & Mean paired saving & Outer mask & Exact mask & Total bytes reduction\\
\midrule
KITTI & 21 & 2.3819 & 2.2008 & 7.46\% & 54.13\% & 45.87\% & 7.61\%\\
ETH3D & 6 & 2.1428 & 1.9597 & 8.55\% & 63.00\% & 53.78\% & 8.41\%\\
HPatches & 73 & 2.4884 & 2.2122 & 11.13\% & 49.83\% & 38.42\% & 13.13\%\\
\midrule
All & 100 & 2.4453 & 2.1947 & 10.21\% & 51.52\% & 40.91\% & 12.34\%\\
\bottomrule
\end{tabular}
\end{table*}

Table~\ref{tab:threelevelarchive} gives the file rates. Mean bpp falls from 2.4453 to 2.1947, a 10.25\% reduction of the mean-bpp ratio and a 10.21\% average paired reduction; summed bytes fall from 24,172,891 to 21,190,023, 12.34\% fewer. All 100 views improve, with per-view savings from 2.78\% to 28.13\%. The 88 views not used in the earlier diagnostic alone give 10.35\% average paired saving and 12.38\% total-byte reduction. A 20,000-resample bootstrap over views gives 95\% intervals of 9.23--11.23\% for mean paired saving and 11.08--13.51\% for total-byte reduction. The union of protected native pixels falls from 51.52\% to 40.91\% on average, 10.62 percentage points. These are absolute rates on a stratified diagnostic, not 950-view means: only paired differences are meaningful.

The cost is not uniform across views. Median construction time for the exact-support prototype is 36.47 s per view versus 1.58 s for the outer archive; means are 44.99 s versus 2.18 s. Repair counts are 20 views with zero rounds, 58 with one, 15 with two, three with three, three with four and one with nineteen; the median is one round and 99 of 100 need at most four. The remaining view, KITTI \texttt{000104} frame 0, needed 19 rounds and restored 40,625 extra source pixels; it took 571.9 s, while its standard outer archive also needed six rounds. Its exact-support file still fell from 152,905 to 123,860 bytes (19.0\% smaller). Excluding it, the mean build time is 39.7 s and the mean number of extra restored pixels is 92.2. The tail illustrates the cost of iterative repair in a prototype, not a failure of termination or replay. The other 99 views need at most four rounds; the earlier twelve-view maximum of four is therefore a small-sample observation, not a global bound. These measurements use an enumeration that first restricts candidates to the interval outer set and then exhaustively checks all shared weights. They cover 100 stratified views, one set of quotas, $\rho=8$, integer readouts and an unoptimized prototype; they do not quantify other readout radii, continuous perturbations, all 950 views, or amortized production encoding cost.

\subsection{Independent integer decoders across platforms}
\label{sec:portability}
To separate format portability from the numerical reproducibility of learned front ends, we implemented two reference decoders independently of the encoder code in pure Python, except for codestream decompression through \texttt{imagecodecs}. The PYR1 decoder implements header and weight-digest validation, inverse lifting, the box pyramid, the integer filters, selection and tie-breaking, using only libjxl for the JPEG XL planes. The primary FAST \texttt{sync} decoder implements guide lifting, the compressed site list, radix-4 residual words, square and ring masks, iterative repair, a FAST-9/16 ring detector, the score measure and the possible-winner envelope, using only CharLS for the JPEG-LS guide. Neither decoder imports the original encoder/decoder modules or OpenCV FAST.

We built 11 conformance rasters: five deterministic synthetic textures and six real crops, two each from KITTI, ETH3D and HPatches. Their sizes range from $132^2$ to $148\times189$ pixels and include odd dimensions and a view with no FAST detections. Each is stored in both integer profiles; the PYR1 files total 82,566 bytes and the FAST packets 99,836 bytes. For PYR1 each vector is checked for 22 allowed integer weights (nominal, refitted, all 16 axis extremes $\pm8e_c$, and four mixed moves) at all three levels: $11\times22\times3=726$ complete ordered-id and score digests per runtime. Decoded raster hashes, plane reconstruction and header/digest checks also agree. For FAST, all 11 packets decode byte-exactly to the reference rasters; the 5,933 raw FAST detections and 1,171 possible-winner envelope sites match in count and in ids/scores digest, and every decoded envelope equals the source envelope.

The same independent code passes all vectors in four runtime environments: local Windows 11 x64 (CPython 3.13.5, \texttt{imagecodecs} 2025.8.2, libjxl 0.11.1, CharLS 2.4.2); local WSL2 Ubuntu 24.04 x64 (CPython 3.12.3, \texttt{imagecodecs} 2026.11.11, libjxl 0.13.0, CharLS 2.4.5); a separate Azure Windows Server 2022 x64 virtual machine (CPython 3.12.10, the same codec versions as local Windows); and a separate Azure Ubuntu 24.04.5 aarch64 virtual machine with ARM Neoverse-N1 processors (CPython 3.12.3, libjxl 0.13.0, CharLS 2.4.5). The outputs are identical across all four. This establishes reproducibility of the integer decode-and-observe path on Windows x86-64, Linux x86-64 and Linux ARM64 independently of the original implementation. Windows Server Core required the Microsoft VC++ 2015--2022 x64 runtime for the native codec extensions; codec and runtime versions are part of the portable artifact. We did not test independent implementations of floating-point descriptors or matchers, PyTorch or CUDA, macOS, Windows-on-ARM, 32-bit or big-endian platforms, nor reimplement all 950 views. Those downstream outputs remain tied to the declared numerical execution described in Sec.~\ref{sec:deploymentcheck}.

\subsection{End-to-end query latency and memory}
\label{sec:querycost}
We measure all 707 target pairs with one fixed query per scene and the same HardNet descriptor, ratio/cell-cap ranking and MNN query matcher. Four primary-profile clients are compared: (i) direct table access reads the protected-patch ROI file and its stored candidate table $W$ without rerunning FAST; (ii) implicit repair decodes the sync stream, re-detects repaired raster sites, then runs the raster query; (iii) explicit repair decodes the support stream, which stores repair locations explicitly, then runs the same raster query; and (iv) direct repaired raster decodes lossless JPEG XL of the final $y$ and runs the raster query. Timing is a single CPU process (AMD Ryzen 9 9955HX, PyTorch 2.14.1 CPU, three threads, OpenCV 4.12, imagecodecs 2025.8.2 with libjxl 0.11.1), one complete pass over all targets after warming HardNet. It excludes disk/network I/O and metric computation. The first table-only pass showed slower descriptor times than all subsequent runs; a repeat table pass matched their descriptor timing, and we report the warmed repeat. Both raw runs are retained in the artifact.

\begin{table*}[t]
\centering\small
\caption{End-to-end target query latency in milliseconds on all 707 pairs (same descriptor and matcher). Mean, median and tail are over targets; peak working set is the process high-water mark over the complete run, including the 625\,MiB warm model/runtime baseline. Direct raster is lossless JPEG XL of the repaired raster.}
\label{tab:e2latency}
\begin{tabular}{@{}lrrrrrrrr@{}}
\toprule
Method & Mean & Median & p95 & p99 & Max & Decode med. & Re-detect med. & Peak WSet\\
\midrule
Direct table & 249.6 & 224.0 & 409.0 & 629.8 & 1131.0 & 19.2 & 0.0 & 1.71\,GiB\\
Implicit repair & 311.1 & 293.4 & 503.0 & 709.6 & 1176.2 & 50.8 & 14.4 & 1.74\,GiB\\
Explicit repair & 272.9 & 252.8 & 428.9 & 617.0 & 1165.5 & 20.6 & 14.6 & 1.73\,GiB\\
Direct raster & 335.3 & 318.1 & 543.5 & 835.4 & 1294.1 & 66.5 & 14.6 & 1.67\,GiB\\
\bottomrule
\end{tabular}
\end{table*}

Table~\ref{tab:e2latency} reports latency and memory. Descriptor plus patch extraction dominates every method: its median is 189.7--191.6\,ms, or 65.2--87.1\% of mean online time; the matching/ratio/cell/MNN remainder is only 2.2--3.0\%, and score lookup is below 0.4\,ms median. Consequently direct table access is fastest (median 224.0\,ms), but explicit repair is within 28.8\,ms median (+12.9\%; mean +9.3\%) and its p95 is 429\,ms. It adds only 0.06\% bytes on these pairs (mean 217,135 to 217,256 bytes) because repair positions are sparse, and its decoder needs 20.6\,ms median versus 50.8\,ms for implicit repair, whose iterative re-detection runs inside decoding. Direct repaired raster is slowest (median 318.1\,ms, +42.0\%) and also 4.0\% larger than the table archive on average. Peak working sets differ by at most 4\%, 1.67--1.74\,GiB over a 624\,MiB after-warm baseline, so in this CPU single-query benchmark the choice is primarily latency and interface, not memory.

The one-time query-side base extraction (detector, HardNet descriptors and base features on the first view of each scene) adds a median 198.8\,ms (mean 223.7, p95 356.2) per scene. Amortized over the five HPatches targets per scene it contributes 50.7\,ms per target; KITTI and ETH3D have one target per scene, so their full query-preparation cost is 182.2 and 248.7\,ms respectively. These costs are outside the target latency in Table~\ref{tab:e2latency}. The benchmark is primary FAST only and is not a GPU, batched-query, disk-I/O or PYR1 dense-detector comparison. Operationally, a table client may rescore stored $W$ but cannot discover sites outside it; a raster client reruns the declared detector and supports every admissible scorer; a PYR1 client additionally needs fixed weights and covers only declared readout perturbations.

The timing runs also illustrate the numerical scope. All four methods produced identical target feature hashes within the current runtime, but those hashes matched the archived floating-point transfer records for 575 of 707 targets. Low bits of learned descriptors can therefore depend on execution state even while integer rasters and selections replay exactly; we make no bitwise cross-environment guarantee for neural inference, training or matching, as distinguished in Sec.~\ref{sec:portability}.

\subsection{Geometric sensitivity of the 54 HPatches flips}
\label{sec:flipsensitivity}
We revisit the direct-table ranking comparison between source and byte-capped JPEG XL. For each of the 580 HPatches pairs we extract the matched coordinate pairs afresh and recompute the RANSAC homography with the protocol of \S5: reprojection threshold 3\,px, seed 43173, at most 2000 iterations and confidence 0.995; success requires four-corner mean error at most 3\,px. This reproduces exactly 365 source and 373 capped successes and 54 flips: 23 successes become failures and 31 failures become successes.

The flips are not confined to tiny perturbation around the decision boundary. Their absolute change in four-corner mean error has median 2.18\,px, interquartile range 1.56--2.76\,px and maximum 8.44\,px; unchanged pairs have median 0.31\,px. Of the 54 flips, 43 change by more than 1\,px and nine by more than 3\,px. Both errors lie in [2.5,3.5]\,px for only seven flips and in [2,4]\,px for 13. The median errors are 3.75$\to$2.13\,px for failure-to-success flips (median improvement 2.07\,px) and 2.00$\to$4.30\,px for success-to-failure flips (median worsening 2.39\,px). For example, \texttt{i\_bridger} image~4 changes from 1.73 to 10.18\,px, while \texttt{v\_azzola} image~1 changes from 9.47 to 2.15\,px.

\begin{table}[t]
\centering\footnotesize
\caption{HPatches decision flips under two threshold sweeps. Decision thresholds change only the success rule on the fixed default homography; RANSAC thresholds re-estimate the homography at seed 43173. The success rule remains 3\,px in the latter block.}
\label{tab:flipsweep}
\begin{tabular}{@{}lrrrrrr@{}}
\toprule
Setting & Threshold & Source & Capped & S$\to$F & F$\to$S & Flips\\
\midrule
Decision & 1.0 & 189 & 192 & 30 & 33 & 63\\
 & 2.0 & 309 & 317 & 28 & 36 & 64\\
 & 2.5 & 347 & 345 & 29 & 27 & 56\\
 & 3.0 & 365 & 373 & 23 & 31 & 54\\
 & 3.5 & 383 & 399 & 21 & 37 & 58\\
 & 4.0 & 401 & 411 & 21 & 31 & 52\\
 & 5.0 & 436 & 438 & 20 & 22 & 42\\
\midrule
RANSAC & 1.0 & 336 & 349 & 19 & 32 & 51\\
 & 2.0 & 363 & 359 & 29 & 25 & 54\\
 & 3.0 & 365 & 373 & 23 & 31 & 54\\
 & 4.0 & 378 & 371 & 35 & 28 & 63\\
 & 5.0 & 386 & 383 & 29 & 26 & 55\\
\bottomrule
\end{tabular}
\end{table}

\paragraph{Threshold dependence.}
Table~\ref{tab:flipsweep} shows that the exact count depends on the threshold convention. Moving the success threshold from 1 to 5\,px gives 42--64 flips and a capped-minus-source net success difference between $-2$ and $+16$; moving the RANSAC reprojection threshold gives 51--63 flips and a net difference between $-7$ and $+13$. Both directions are present at every setting. Thus the net success gain at 3\,px is not invariant, whereas the existence of two-way decision changes is.

\paragraph{RANSAC seeds.}
With the 3\,px reprojection and 3\,px success thresholds fixed, we repeat the paired RANSAC fits for seeds 43173, 0, 1, 7, 42, 123, 2026, 31415, 271828 and 999983, resetting the OpenCV seed before each fit. All ten runs give exactly 54 flips, 23 success-to-failure and 31 failure-to-success flips, and 365/373 successes. The per-pair flip mask is identical across seeds: 54 pairs flip under all ten seeds and 526 under none. The default result is therefore not a favorable random-sampling outcome.

\paragraph{Validation.}
Our re-extracted source errors agree with the archived rows to $5.8\times10^{-10}$\,px. For capped targets, 579 of 580 archived errors agree to numerical precision; the exception is the degenerate failure \texttt{v\_charing} image~2, whose archived and recomputed errors are both far above 3\,px. It remains a failure and all count-based conclusions are unchanged.

\subsection{Independent trained scorer revisions and model-specific incremental updates}
\label{sec:trainedrevisions}
All revisions in this subsection concern the PYR1 shared integer readout at $\rho=8$, not the additive FAST budget $D$ used in the primary profile. We evaluate 32 independently trained nonlinear local scorer revisions on six held views each, giving 192 model--view cases. All models are trained only on KITTI development images 0--99; the evaluation views are held out. A revision is a deterministic integer scorer on the three-level pyramid. For a revision whose evidence lies outside the frozen archive, the increment is a model-specific patch stream: we keep the original base archive, add only the original pixels missing around the new model's selected sites, and encode those additions as two sparse lossless JPEG XL planes (the extra-position mask and extra values) plus a 16-byte header. Decoding the base archive and restoring those extra pixels yields a raster on which both the original family and the new model pass the same ID/score checks. The reported total is base bytes plus this actual delta, not a re-encoding of a different archive.

\begin{table}[t]
\centering\footnotesize\setlength{\tabcolsep}{3pt}
\caption{Independent nonlinear scorer revisions evaluated against the frozen PYR1 $\rho=8$ archive (six held views per model). Zero delta means the base archive alone reproduces the new model's exact selected IDs and scores. Extra pixels and delta bytes are maxima over the cases that need a delta.}
\label{tab:trainedrevisions}
\begin{tabular}{@{}lrrrrrr@{}}
\toprule
Family & M & Params & Zero & Delta & Max pix & Max B\\
\midrule
Patch residual MLP & 18 & $\le$0.1M & 99 & 9 & 1,431 & 1,041\\
Deep MLP & 6 & $\le$10.6M & 36 & 0 & 0 & 0\\
Dilated CNN, r=17 & 5 & $\le$1.80M & 0 & 30 & 9,258 & 8,945\\
Residual CNN, BN & 3 & $\le$88.5M & 18 & 0 & 0 & 0\\
\midrule
Total & 32 & --- & 153 & 39 & 9,258 & 8,945\\
\bottomrule
\end{tabular}
\end{table}

Table~\ref{tab:trainedrevisions} summarizes the result. All 192 cases reproduce the new model's selected IDs and integer scores exactly. In 153 cases the frozen $\rho=8$ archive alone is sufficient: no clipping of the new model and no extra raw pixels are needed. The remaining 39 cases need a model-specific delta of at most 9,258 pixels (1.90\% of the image) and 8,945 bytes. For every one of the 192 cases, total storage (base archive plus delta) is smaller than lossless JPEG XL of the same image: mean saving is 27.35\% per view, minimum 12.04\%, and total bytes over all cases save 27.55\%.

Parameter count is not the trigger for an update. The six deep MLPs, including a 10.6M-parameter model, and all three BatchNorm residual CNNs, including the largest model with 88.5M parameters trained in a 75GB-memory run, need zero delta on all six evaluation views. Their selected sites still fall inside the frozen archive's possible-winner evidence. The five dilated CNNs have effective receptive radius 17, one pixel beyond the archived radius 16, and all 30 of their cases need a delta; yet these deltas remain small and the total bitrate still beats lossless JPEG XL. Thus a larger trained model can be supported either directly by the frozen archive, when its actual selected evidence is already covered, or by a small model-specific update when its receptive field exceeds the archived one.

The incremental mechanism is not limited to these neural scorers. We also test three integer readouts independently refitted to different dev supervision targets and far outside the frozen $\rho=8$ weight ball. On 38 held views per model (114 cases), keeping the base archive and adding only that model's missing pixels gives exact replay in every case, and total storage remains below lossless JPEG XL in all 114 cases (total-byte saving 30.29--31.49\% by model, including the delta; supplement data include the actual sparse planes and header).

Scope: these revisions use a local scorer interface (5$\times$5 patch residual MLPs or 33$\times$33 fully convolutional scorers), trained from scratch on dev data and evaluated on six held views per model; they are not arbitrary global backbones, nor do we claim a single frozen archive predicts an unknown future architecture without any update. The zero-delta cases require no original image at update time. The delta cases assume the encoder still has access to the original image or its protected raw pixels when the new model is trained; the old archive is retained and still serves its certified family.

\subsection{Additional comparisons and evaluation scope}
\label{sec:additionalscope}
Cross-view repeatability and same-input replay are different questions. Detectors such as R2D2~\cite{r2d2} are trained to be repeatable and discriminative across viewpoints, and matched-count/overlap protocols~\cite{lencdet} evaluate detector repeatability on homography pairs. Those protocols compare detections on two different images (or warped versions of an image); our equivalence instead fixes the input seen by the encoder and a later scorer on the same archived view. It makes no claim about repeatability under a new viewpoint. Updateable image-based localization systems such as ImLoc~\cite{imloc} take a broader route: they retain original images, dense depth, poses and intrinsics so that correspondence search can be deferred or revisited. This is useful for a different goal and does not require exact replay of a fixed local scorer; our contract is narrower and fixes the local observation interface so that its required raw evidence can be quantified. It is therefore not a same-contract codec baseline.
Repair preserves winners without requiring the extra-site set to shrink monotonically. A retained source winner keeps its cell maximum; with $H_i=\max\{M_{c(i)},K\}$ the combined threshold cannot fall below its source value. An omitted cell's own maximum need not be preserved because the global cutoff already lies above it. At termination every reconstructed unbonused winner belongs to the protected set with its source responses, so no winner is lost while extra sites remain excluded. This is the invariant behind finite recovery.

Our HPatches inlier and homography quantities are controlled end-point diagnostics for the replay question: verified matches within three pixels and a deterministic RANSAC corner-error criterion. They are not the official HPatches descriptor mean-average-precision metrics, and we do not use them to claim descriptor ranking performance. The homography analysis is valuable precisely because mean inliers can remain nearly unchanged while individual decisions move: the 54 changed decisions reported in Sec.~\ref{sec:flipsensitivity} are 54 changed outcomes in a regression gate or map-update audit, even when average geometry looks nearly identical. This is the concrete archival workflow value of replay; it is an audit/regression property, not a promise of higher average accuracy or a replacement for target-driven localization systems.
\section{Earlier interface studies: verification, pooling and descriptor replacement}
\label{sec:earlier}
This section collects three studies from earlier archived versions of this work. They use separate protocols and files, and they do not change the guarantees or rates of the primary FAST stream or PYR1 above. The first two broaden the question from rerunning a detector to two other uses of a decoded image: certifying the top-1 decisions of two frozen classifiers, and reproducing the first pooling layer of a frozen network from a stored feature tensor. The third returns to descriptor replacement under an earlier FAST-with-suppression profile: it archives selected patches, repairs ranking drift after near-lossless coding, and then queries the decoded rasters with upright ORB and with HardNet. The remaining earlier material, on conditional cover bounds for arbitrary recomputation tasks, is not needed for the claims proved in this paper.

\subsection{A shared image accepted by two frozen classifiers}
\label{sec:classify}
We use the full Imagenette validation split~\cite{imagenette}, its 160-pixel release, decoded to RGB. The output space keeps all 1,000 ImageNet classes; no ten-class fine-tuning is performed. The two frozen classifiers are torchvision ResNet-18~\cite{resnet} and Swin-T~\cite{swin}, with their standard V1 transforms: bilinear resizing to short side 256 and bicubic resizing to 232, respectively, followed by a central $224\times224$ crop. The peak constraint on the image is imposed before either transform.

Each color plane is coded with JPEG-LS and a nine-byte framing field records a reflection flag and two stream lengths. We first try $\mathrm{NEAR}=4$. When either top prediction differs from that on the original RGB image, we encode the horizontally reflected image at $\mathrm{NEAR}=4$ and undo the reflection at decoding; this changes the predictive context while retaining the same error bound. If needed we try the normal scan at $\mathrm{NEAR}=2,1,0$ in that order. The encoder selects the first packet that reproduces both reference decisions. No class label is transmitted or used in the search. Lossless coding guarantees termination, and both networks are rerun after decoding each selected packet.

\begin{table}[t]
\centering\footnotesize
\caption{Top-1 decisions on all 3,925 validation images of the earlier classifier study. Accuracy is measured in the full 1,000-class space. Changes count disagreement with each network's original decision.}
\label{tab:classification}
\begin{tabular}{@{}lrrrr@{}}
\toprule
&\multicolumn{2}{c}{Accuracy (\%)}&\multicolumn{2}{c}{Changes}\\
\cmidrule(lr){2-3}\cmidrule(l){4-5}
Network & Original & NEAR 4 & NEAR 4 & Verified\\
\midrule
ResNet-18 & 67.16 & 67.87 & 283 & 0\\
Swin-T & 79.21 & 78.80 & 253 & 0\\
\bottomrule
\end{tabular}
\end{table}

Table~\ref{tab:classification} shows why changes in aggregate accuracy can hide individual errors. On ResNet-18, 66 correct predictions became wrong and 94 errors became correct. For Swin-T the counts were 89 and 73. Both predictions changed on 46 images. Checking only ResNet-18 would have accepted 207 ordinary reconstructions on which Swin-T changed. These are agreement counts with the reference networks, not an accuracy improvement.

Of the 490 initial failures, reflection resolved 123, the two tighter tolerances resolved 169 and 101, and 97 used lossless coding. Charging three planes per spatial pixel, the verified archive took 6.094 bpp, compared with 5.758 without verification, 6.662 with immediate lossless fallback on disagreement, and 13.100 for all-lossless storage. Each extra trial requires running the classifiers at encoding. Agreement follows from the acceptance test. The measured result is the rate needed by this search, with no guarantee on intermediate features, new models or true labels.

\subsection{What survives the first pooling layer of ResNet-18?}
\label{sec:pooling}
We evaluated the ImageNet-1K V1 checkpoint of ResNet-18~\cite{resnet} on the 100 BSDS300 test images~\cite{bsds} and the 24 Kodak photographs~\cite{kodak}. We used the standard RGB input, resized the short side to 256 by bilinear interpolation and took a central $224\times224$ crop. A NumPy implementation ran the network in single precision. The first pooling layer uses overlapping $3\times3$ windows with stride two and one pixel of $-\infty$ padding; the first valid maximum in raster order wins.

\paragraph{A limit of pixel protection.}
We quantized each eight-bit crop component to the nearest multiple of nine, clipping at 255. At peak error four, the first pooling locations differed from those of the original crop in 17.10\% and 20.87\% of windows on BSDS300 and Kodak, respectively. We then restored all horizontal and vertical comparisons within each channel, giving ties to the later pixel. Different quantization bins already fix the order. Within bins we propagated upper caps and then raised winners as required. All 37,164,288 comparisons were correct and the peak error remained four. Yet pooling locations changed on every image, in 15.17\% and 18.30\% of windows. The top prediction changed on 9 of 100 and 4 of 24 images. Agreement is with the reference network, without using ground-truth class labels.

\paragraph{Changing the stored object.}
Let $a$ be the $64\times112\times112$ post-ReLU tensor before pooling on the original crop. We stored $s=\max(a)/255$ in single precision and formed $x=\operatorname{round}(a/s)$ in eight bits. This quantization alone changed 9.95\% and 12.77\% of the floating-point winner locations. The new contract is relative to $x$. It requires both the maximum value and its first location on each window, with peak error $B$ on the activations. It gives no guarantee on RGB pixels.

\paragraph{Local choices and overlap.}
Set $D=2B+1$, $k_i=\lfloor(x_i+B)/D\rfloor$ and $z_i=\min(255,Dk_i)$. In a window let $A$ collect all sites with the largest bin index, whose integer bin is $[L,U]$. Exactly $1+|A|(U-L)$ pairs are attainable. At maximum $L$, every site in $A$ equals $L$; at any larger maximum we may raise any one of them alone from $L$ to that value. For proposed pairs $(t_W,w_W)$ on overlapping windows $W$, define
\[
 c_i=\min_{W\ni i}\bigl(t_W-\mathbf{1}_{\{i<w_W\}}\bigr).
\]
A site chosen by several windows must receive a consistent value within its bin and at most $c_i$; every other site's lower bin endpoint must be at most $c_i$. These necessary conditions suffice: assign the winners their stated values and clip each other $z_i$ to $c_i$ from above. Each earlier competitor is then strictly smaller and each later one at most the target. As $x_i\le c_i$, no coordinate error increases. Thus one reconstruction suffices per feasible joint answer. We checked this criterion on all 16,220 candidate tuples for three overlapping triples with stride one on five samples in $[0,6]$, for $B=1,2$. Enumeration agreed in every case, including 4,027 feasible tuples.

\begin{table}[t]
\centering\footnotesize
\caption{ResNet-18 feature packets in bits per input activation, including framing. Base has no task guarantee. The last three columns reconstruct identical tensors with exact pooled values and positions (earlier pooled-feature study).}
\label{tab:network}
\begin{tabular}{@{}lr rrrr@{}}
\toprule
Images & $B$ & Base & Packed & Shared & Rank\\
\midrule
BSDS300 &1&2.884&3.797&3.513&3.452\\
        &4&1.821&3.041&2.856&2.795\\
        &8&1.277&2.671&2.518&2.495\\
\midrule
Kodak   &1&2.649&3.549&3.325&3.234\\
        &4&1.606&2.806&2.678&2.590\\
        &8&1.101&2.474&2.364&2.322\\
\bottomrule
\end{tabular}
\end{table}

\paragraph{Packet costs.}
We coded the bin index $k$ and the correction stream separately with Zstandard level six. The 20-byte header includes the scale, shape, mode, $B$, format tag and base length. For window $W$ let $d=t_W-\max_{i\in W}z_i+B$. Packed sends one byte $Dr+d$ per window before compression, with $r$ the zero-based full offset. Rank changes only $r$ to the winner's ordinal in $A$. Shared scans the union of candidate sites, sending zero for each nonwinner and $1+d$ for each distinct winner. Pooling over these winners recovers every pair.

Rank beat Packed on all 372 image--budget pairs (Table~\ref{tab:network}). At $B=4$ its side stream cost 0.974 and 0.984 bits per activation, saving 20.17\% and 18.03\% over Packed. Shared was smaller than Rank on 9 of 100 BSDS300 images at this tolerance. Losslessly coding $x$ cost 4.196 and 3.968 bits per activation. Sending only the maxima and full offsets cost 1.841 and 1.761, but provided no bounded-error feature tensor.

At $B=4$ the base missed 29.85\% and 32.41\% of locations and 68.27\% and 67.68\% of values. Across the three budgets all 74,661,888 window checks passed after decoding, with each peak bound satisfied. Re-pooling and multiplying by $s$ reproduced every one of the 1,000 logits bit for bit on every run relative to the same quantized reference. The classifier uses pooled values alone; positions were verified separately.

\paragraph{Numerical reproducibility.}
In a separate CPU replay with torchvision 0.23, all 124 top predictions agreed with NumPy and the largest absolute difference in floating logits was below $2.01\times10^{-5}$. Floating winners differed in 54 of 24,887,296 windows. Eight were exact ties in NumPy and the largest selected-value gap was below $4.8\times10^{-7}$. Independently quantizing the two stems changed 69 locations between implementations. On identical integer inputs all winners agreed. On torchvision's own tensors, Rank at $B=4$ again reproduced every pooled pair and logit exactly within that implementation. These checks are interface-specific; neither this section nor the classifier verification is a cross-platform determinism claim for PYR1 or for the primary FAST files.

\subsection{Replacing upright ORB by HardNet after repair}
\label{sec:orbreplay}
This archived study asks a complementary descriptor-interface question. A stereo archive initially serves upright ORB matching. A later consumer changes only the descriptor to HardNet, while continuing to detect corners and form the ranked list from the decoded raster. Can the same repair construction make the new consumer reproduce the source computation even though the encoder never saw either descriptor?

\paragraph{Protocol.}
We use all 200 KITTI 2015 training stereo scenes at time 10, forming 200 left/right pairs and 400 native-resolution grayscale rasters (186,229,292 pixels). The peak bound is $B=4$, the cap is $k=256$, and the requested patch radius is $r=16$. The detector is the OpenCV 4.12 CPU FAST-9/16 with threshold 20, strict nonmaximum suppression, and centers closer than 20 pixels to a border omitted; ties are ordered by row and then column. We require the exact ordered centers, responses and the $33\times33$ source neighborhood around each selected center. This protocol predates the $16\times16$ cell quotas and bounded additive bonus family of the primary profile; rates and guarantees below are reported only for this earlier protocol.

Each source raster is encoded as a near-lossless JPEG-LS base with $\mathrm{NEAR}=4$ plus either residual words or a lossless region plane for an initial protected union. A 21-byte header records the profile. The iterative archive restores the selected patches and their detector reads, reruns the detector on the current reconstruction, and restores the source pixels read by newly entering centers. The encoder and decoder run the same deterministic loop; the decoder needs no transmitted repair history. We also tested a single pass over connected threatening components and a detector-free variant that transmits the entrant centers explicitly. Every tested archive decoded to peak error at most four and reproduced all 400 selected lists and their raw patches.

\begin{table}[t]
\centering\footnotesize
\setlength{\tabcolsep}{3pt}
\caption{Rates of the earlier ORB/HardNet protocol on 400 KITTI grayscale views. Complete files, including headers and side fields, are divided by total grayscale pixels.}
\label{tab:oldrates}
\begin{tabular}{@{}lrp{4.25cm}@{}}
\toprule
Archive & bpp & What it supplies \\
\midrule
JPEG-LS, $\mathrm{NEAR}=4$ & 1.3553 & Ordinary base; all 400 ranked lists drift \\
Base + ORB cache & 1.3938 & Stored original ORB features, read directly \\
Selected patches only & 2.0409 & Exact source patch pixels; 354/400 lists still drift \\
Iterative repair & 2.0421 & Exact lists, scores and patches; recompute descriptors \\
Portable repair & 2.0425 & Same observations without detector calls at decode \\
Lossless JPEG XL & 3.4015 & All pixels exact \\
\bottomrule
\end{tabular}
\end{table}

Table~\ref{tab:oldrates} lists the costs. Restoring the union of source selected patches without repairing new entrants costs 2.0409 bpp but leaves 354 of 400 ranked lists incorrect. Iteration reads only 70,692 additional pixels over the initial union, costing 29,312 bytes or 0.00126 bpp; the resulting archive averages 2.0421 bpp. A one-pass component guard gives 2.0423 bpp and the detector-free variant 2.0425 bpp. The saving over lossless JPEG XL (3.4015 bpp) comes mainly from relaxing fidelity outside the repaired support, not from the small repair increment. An explicit ORB cache on the ordinary base costs 1.3938 bpp and directly supplies the original ORB features, but a later descriptor would still need its own evidence.

\paragraph{Descriptors and matching.}
The encoder uses neither descriptor. For ORB~\cite{orb} we use the OpenCV upright configuration with one level, patch size 31, angle zero and the default sampling pattern. Its sample offsets lie within 13 pixels and Gaussian smoothing adds three, so the radius-16 raw patch contains all descriptor reads. Descriptors at the ordered centers are matched by mutual nearest neighbors (MNN) under Hamming distance. For HardNet~\cite{hardnet} we use the public pre-trained model on the raw $32\times32$ patch (offsets $-16,\ldots,15$), per-patch standardization and normalized 128-dimensional descriptors, with Euclidean MNN. Both pipelines are evaluated from decoded pixels; the descriptors are never stored in the repaired archive.

\begin{table}[t]
\centering\footnotesize
\setlength{\tabcolsep}{3pt}
\caption{Descriptor replacement on the 200 KITTI pairs of the earlier protocol. MNN gives the number of matches per pair. Retained counts original matched left/right coordinate tuples still present; identical counts pairs whose complete match set equals the source's.}
\label{tab:oldmatches}
\begin{tabular}{@{}llrrr@{}}
\toprule
Descriptor & Input & MNN & Retained & Identical\\
\midrule
ORB & Ordinary base & 30,497 & 23,357 & 0 \\
    & Selected patches only & 31,121 & 30,677 & 12 \\
    & Repaired archive & 31,105 & 31,105 & 200 \\
\midrule
HardNet & Ordinary base, supplied centers & 34,061 & 33,521 & 3 \\
        & Repaired archive & 34,128 & 34,128 & 200 \\
\bottomrule
\end{tabular}
\end{table}

Table~\ref{tab:oldmatches} reports the matching results. On the ordinary near-lossless base the ORB detector drifts and produces 30,497 matches, only 23,357 of which are original coordinate pairs; none of the 200 pairs has the source's complete match set. Restoring the exact source selected patches without repair recovers most overlaps (31,121 matches and 30,677 retained), but detects extra sites: only 12 of 200 complete outcomes agree. After iterative repair, the reconstructed grayscale rasters reproduce the ordered ORB centers and responses, all 31,105 source ORB descriptor bytes, and all 31,105 matches exactly; every one of the 200 complete match sets is identical. This includes all original errors: of 5,177 labeled source ORB matches, 4,615 are within three pixels of the ground-truth KITTI disparity projection, and the archive reproduces both the pass and the failures.

HardNet makes the limitation of ordinary base pixels sharper. Even when the correct original center list is supplied to the ordinary near-lossless base, every one of the 102,089 selected HardNet descriptors changes. The number of matches falls only from 34,128 to 34,061 and 33,521 original pairs remain (98.22\%), but only 3 of 200 pairs have the identical complete match set. Recomputing HardNet from the repaired archive, without supplying center indices, yields exactly the source's 102,089 descriptors and all 34,128 matches; all 200 complete outcomes agree. Thus an average or even near-complete overlap of matches is a weaker property than replaying the full ordered result.

\paragraph{Scope and verification.}
This is an exploratory archived protocol on KITTI training views, not an independent test cohort. Its byte totals use an earlier archive format and a detector with suppression and no cell quotas; absolute bpp values must not be compared with the primary and PYR1 rate tables in the main paper. It covers replacing the descriptor inside the fixed upright single-scale FAST/ORB/HardNet pipeline; it does not prove replay of the full ORB pyramid, automatic orientation, an arbitrary learned detector, or arbitrary networks. Its encoder needs only the detector and pixels; descriptor identities and weights are supplied by the consumer. In a separate check accompanying this revision, the archived record audit passes, and a fresh rerun of four pairs (eight views) reproduces the recorded packet/raster hashes and byte-identical ORB and HardNet outputs for both descriptors on the repaired rasters. The remaining 192 pairs are supported by the original archived logs and record consistency checks.

\section{Exploratory query-conditioned rescoring: protocol, tables and illustration}
\label{sec:queryextra}
The main paper condenses this exploratory study for space. We provide its complete protocol and supplementary tables here. It was designed after observing the modest gains of single-image rescoring and is not a prespecified independent replication.

\paragraph{Ratio-test bonus.}
Consider a stored frame paired with a new query by retrieval or localization. Compute the archived frame's unbonused list and hold descriptors fixed. For each candidate let $d_1,d_2$ be its two smallest Euclidean descriptor distances to the query list. We repurpose the nearest-neighbor ratio test~\cite{sift} as a bonus before selection: $b_i=D\,\mathbf{1}\{d_1<0.8\,d_2\}$, with zero bonus if fewer than two query points exist. The target descriptor is computed from its own patch, making the rule a member of the main paper's bounded-bonus family for each fixed query. The final matcher still uses mutual nearest neighbors without ratio filtering. Rescoring both images against the other's unbonused list requires descriptors at all possible sites and additional query-time distance computations.

\begin{table}[t]
\centering
\caption{\textbf{Query-conditioned selection.} Same HardNet descriptors and final matcher. The first three columns give inliers per pair. The last two give HPatches inlier precision and homography success at three pixels (\%).}
\label{tab:query_s}
\small
\begin{tabular}{@{}lrrrrr@{}}
\toprule
Rescored & KITTI & ETH3D & HP & Prec. & Hom.\\
\midrule
Neither & 23.09 & 46.00 & 74.70 & 66.7 & 61.7\\
Target & 24.64 & 51.33 & 84.04 & 70.9 & 63.4\\
Both & 25.54 & 53.04 & 90.00 & 73.2 & 62.9\\
\bottomrule
\end{tabular}
\end{table}

We use the left or first view as query and the other view as the archived target.
Table~\ref{tab:query_s} shows the effect of the ratio-test bonus.
With a fixed query list the gain is 1.55 $[1.23,1.89]$ inliers per KITTI pair, 5.33 $[3.22,7.89]$ on ETH3D, and 9.35 $[8.33,10.42]$ on HPatches.
Only 15.51 target points per HPatches pair change on average.
Rescoring both sides gains 15.99 matches under illumination changes and 14.64 under viewpoint changes.
The archive reproduces every result.

The target-only change in HPatches homography success is inconclusive at $+1.72$ percentage points $[-0.86,4.31]$.
On 24 additional Middlebury 2021 pairs~\cite{mb21}, target rescoring raises the count from 98.21 to 110.04. On ten Middlebury 2014 pairs~\cite{mb14} it rises from 101.60 to 121.40.

\begin{figure*}[t]
\centering
\includegraphics[width=.98\textwidth]{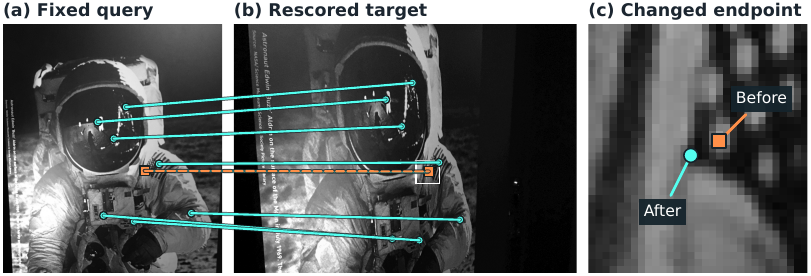}
\caption{\textbf{Revisiting an archived target.}
HPatches \texttt{v\_astronautis}, images 1 and 4, selected by median inlier gain among 295 viewpoint pairs (ties sorted by name and frame).
Eight new inliers (cyan circles) displace one (orange square). We omit 63 common inliers. The shoulder crop enlarges two links sharing a query point.}
\label{fig:query_s}
\end{figure*}

\paragraph{Changing the descriptor.}
Figure~\ref{fig:query_s} shows the HardNet result.
Using compact descriptors without their learned logits, one-sided rescoring gains 7.56 HPatches inliers $[6.62,8.57]$ for the CNN and 7.92 $[6.93,8.94]$ for the transformer.

\paragraph{Query specificity.}
Assigning bonuses from the next scene's first frame in cyclic order but matching the correct query gives only 23.06, 46.26 and 74.67 inliers per pair.

\begin{table}[t]
\centering
\caption{\textbf{Same query, different target files.}
All rows apply the ratio-test bonus to the target.
The middle columns count verified matches per pair.
Exact counts pairs (out of 707) with identical target features, scores, order, matches and distances relative to the source.}
\label{tab:budget_s}
\small
\begin{tabular}{@{}lrrrr@{}}
\toprule
Target & KITTI & ETH3D & HP & Exact\\
\midrule
Fixed-point file & 24.59 & 51.22 & 83.92 & 39\\
JPEG-LS, error four & 24.47 & 50.48 & 82.33 & 0\\
Byte-capped JPEG XL & 24.57 & 51.52 & 83.94 & 28\\
Exact replay & 24.64 & 51.33 & 84.04 & 707\\
\bottomrule
\end{tabular}
\end{table}

We then hold the true query fixed and change only the target file (Table~\ref{tab:budget_s}).
For JPEG XL we keep a lossless stream if it fits, otherwise search for a lossy stream within the same byte ceiling.
The 28 exact JPEG XL outcomes all use lossless streams.
Its HPatches inlier difference relative to our archive is $-0.11$ $[-0.28,0.06]$.
Average inliers alone thus provide little reason to require exact replay.

\begin{table}[t]
\centering
\caption{\textbf{Using the same target descriptors.} HPatches with a fixed query. The second column gives the mean target list length. Precision and homography success are percentages. Filtering follows MNN. The other rules act before MNN.}
\label{tab:uses_s}
\small
\begin{tabular}{@{}lrrrr@{}}
\toprule
Rule & Points & Inliers & Prec. & Hom.\\
\midrule
Fixed & 250.0 & 74.70 & 66.7 & 61.7\\
Fixed + filter & 250.0 & 57.06 & 91.4 & 53.4\\
Bounded bonus & 250.0 & 84.04 & 70.9 & 63.4\\
Rank $W$ by ratio & 250.0 & 89.36 & 70.7 & 62.9\\
All of $W$ & 573.2 & 93.89 & 68.3 & 64.3\\
\bottomrule
\end{tabular}
\end{table}

Table~\ref{tab:uses_s} compares uses of the same target descriptors; direct ranking by descriptor ratio is discussed in the main paper's storage and computation section. It is a table-rank test, distinct from bounded-bonus target rescoring. In particular, the reported 54 changed HPatches homography decisions for capped JPEG XL belong to this direct-ranking test and include both gains and losses, not to the query-conditioned bonus above.

\section{Deployment checklist and numerical scope}
\label{sec:deploymentcheck}
An archive is reusable only together with the observation contract that its bytes were encoded for. The experiments freeze the following items; a production archive should record them as a versioned profile rather than relying on the reader to reconstruct them from the paper.

\paragraph{FAST and guide profile.}
Store $B=4$, the exact integer guide quantizer $q_p=\lfloor(x_p+B)/(2B+1)\rfloor$ and lifting rule $G_p=\min\{255,(2B+1)q_p\}$, radius $r=16$, detector family and threshold, and the response semantics. The primary profile uses FAST-9/16 with the sixteen ring positions, sixteen length-nine arcs, threshold 20, no nonmaximum suppression, proposals at every valid site, radius-16 patches, $16\times16$ cells anchored at the raster origin, per-cell best then global top $k=256$, and the fixed score-first tie order. The file header records its numeric fields, mode and format signatures. JPEG-LS and base-nine word conventions must be retained for the primary stream; a different decoder is not covered merely because it is also called JPEG-LS or FAST.

\paragraph{Dense and learned profiles.}
Store the exact integer kernels $w_c$, nominal readout $v_0$, allowed perturbation norm $\rho=8$, quotas $(192,48,16)$ for the three-level PYR1 profile, the total orders and the weight digest that the 47-byte header constrains. The decoder reconstructs the raster from the two lossless planes without a model; scoring a later consumer also requires the exact weight vector within the allowed family. Retain the resampler conventions: factors $1,2,4$, rounded box averages on complete $f\times f$ blocks, aligned level coordinates, radius-16 level patches and radius-2 repair reads. Model or weight files are shared external artifacts, not embedded in PYR1; an archive with a different weight object is a different profile.

\paragraph{Descriptors, matchers and supervision.}
For a future descriptor or matcher, retain its weights, preprocessing, cropping offsets, normalization, dtype and list-order conventions. The primary patch table supplies raw pixels; it does not store descriptor weights. For the trained patch networks and the query-conditioned tests, retain checkpoints, random seeds, optimizer state only if resuming training, augmentation, batch composition, thread counts and the CPU/GPU software stack. Labels, calibration, depth maps, retrieval galleries and query images are external inputs and are not charged to image bytes in the reported rates.

\paragraph{Platform-independent and environment-dependent parts.}
The integer computations of the primary FAST and dense profiles are defined by integer arithmetic and total order. Raster decoding from the stored lossless streams is exact on any conforming implementation. Floating-point descriptors, learned matchers, pooling outputs and homography solvers are reproducible exactly here only within the declared numerical execution: changing batching changed CNN descriptor components by up to $2.39\times10^{-7}$, changing HardNet threads changed six of ten arrays, and a separate CPU backend changed floating pooling locations; the supplement reports those controls. Reproducing those downstream outputs on another platform therefore requires the same environment, or a new validation against the reference before claiming replay. A hash manifest checks local consistency but is not an external timestamp or a proof that an unknown future program is covered. Independent pure-Python decoders of the PYR1 and primary FAST integer profiles reproduce the reference observations on conformance vectors in four Windows/Linux environments, including an ARM64 virtual machine (Sec.~\ref{sec:portability}); the floating-point descriptor and matcher components remain outside that portability check.

\section*{LLM Usage Statement}
OpenAI Codex assisted with literature searches, problem formulation, proofs, experimental design, code, execution, analysis, plots and drafting both documents. Google Gemini helped edit an earlier draft. The reported measurements come from the experimental code.
{\small\bibliographystyle{ieeenat_fullname}\bibliography{refs,transfer}}